\documentclass[10pt,twocolumn,letterpaper]{article}
\ifdefined\ReviewVersion
    \usepackage[review]{cvpr}
\else
    \usepackage[pagenumbers]{cvpr}
\fi
\usepackage{times}
\usepackage{graphicx}
\usepackage{amsmath,amssymb}
\usepackage{booktabs,tabularx,array}
\usepackage{placeins}
\ifdefined\ReviewVersion\else\usepackage{balance}\fi
\usepackage{xcolor}
\definecolor{dirtink}{HTML}{243746}
\definecolor{dirtblue}{HTML}{2DA8F7}
\definecolor{draftink}{HTML}{35617D}
\usepackage[pagebackref,breaklinks,colorlinks,allcolors=draftink]{hyperref}
\def\confName{CVPR}
\def\confYear{2027}
\newcommand{\dirtflow}{Dirtflow}
\newcommand{\trellis}{TRELLIS}
\newcolumntype{Y}{>{\raggedright\arraybackslash}X}

\usepackage{latexml}
\newcommand{\teasercaption}{Text-guided generation in Minecraft. Each image shows the exact prompt used. The first two rows start in empty space; the last row includes terrain, shown in the smaller input views. Further examples and sampling settings are in the supplement.}
\iflatexml
\title{Dirtflow: Adapting 3D Generative Models for Minecraft World Editing}
\else
\title{\ifdefined\ReviewVersion\else
    \makebox[\textwidth][c]{\raisebox{1.05em}[0pt][0pt]{\includegraphics[height=3em]{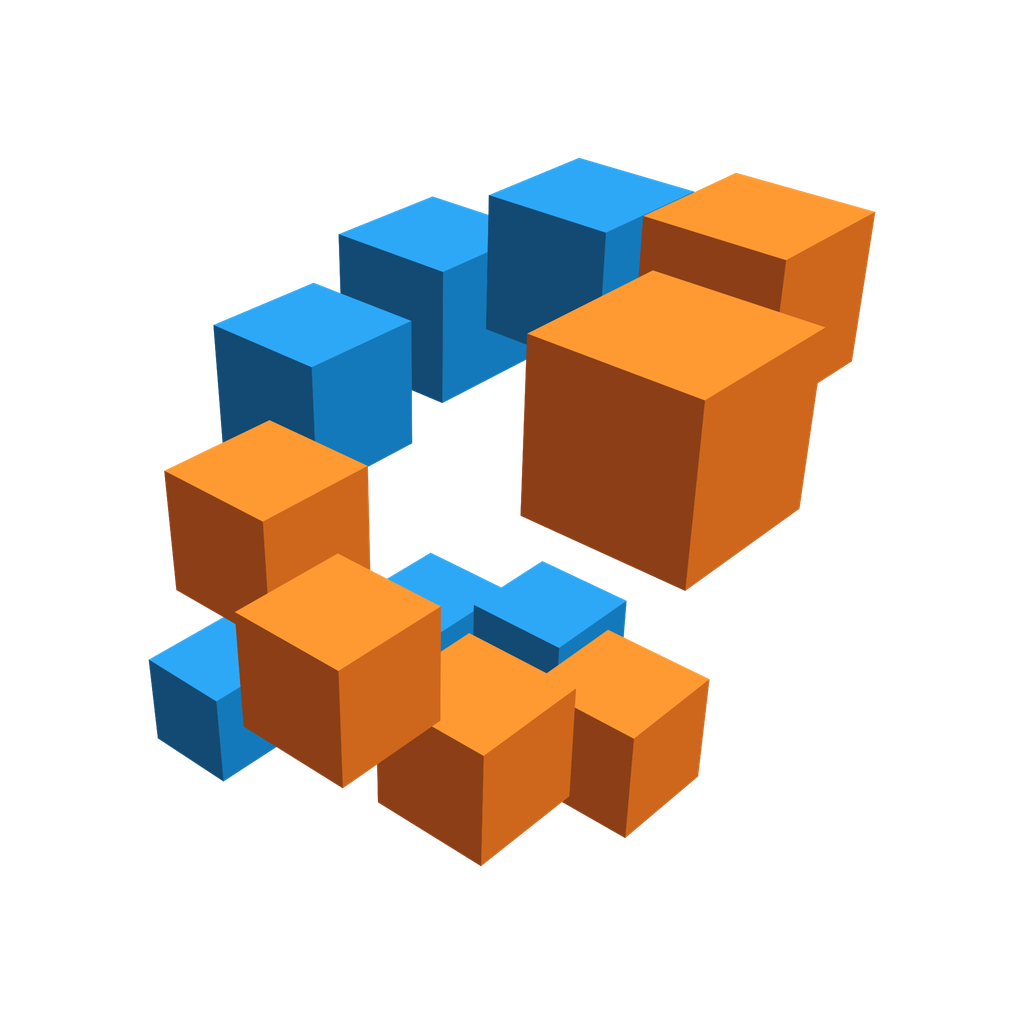}}}\\[-\baselineskip]
    \fi Dirtflow: Adapting 3D Generative Models\\
    for Minecraft World Editing}
\fi
\author{Ivan Banny\\
    {\fontsize{9}{10.8}\selectfont Eindhoven University of Technology}\\
    {\small\url{https://github.com/IvanBanny/dirtflow-v0}}}

\begin{document}
\raggedbottom
\setcounter{dbltopnumber}{1}
\iflatexml
\maketitle
\begin{figure*}
    \centering
    \includegraphics[width=0.86\textwidth]{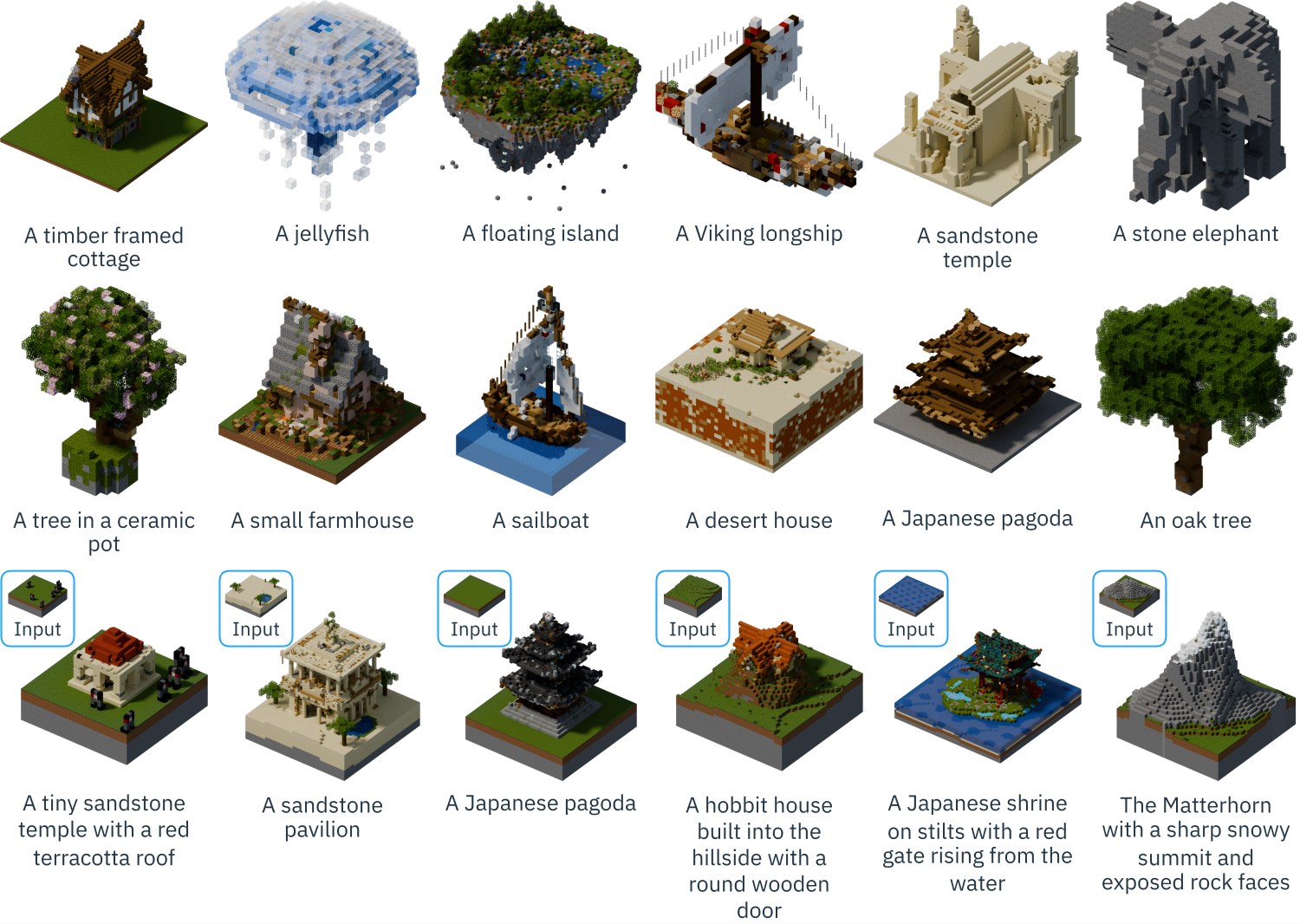}
    \caption{\teasercaption}
    \label{fig:teaser}
\end{figure*}
\else
\twocolumn[{
    \renewcommand\twocolumn[1][]{#1}
    \maketitle
    \centering
    \includegraphics[width=0.86\textwidth]{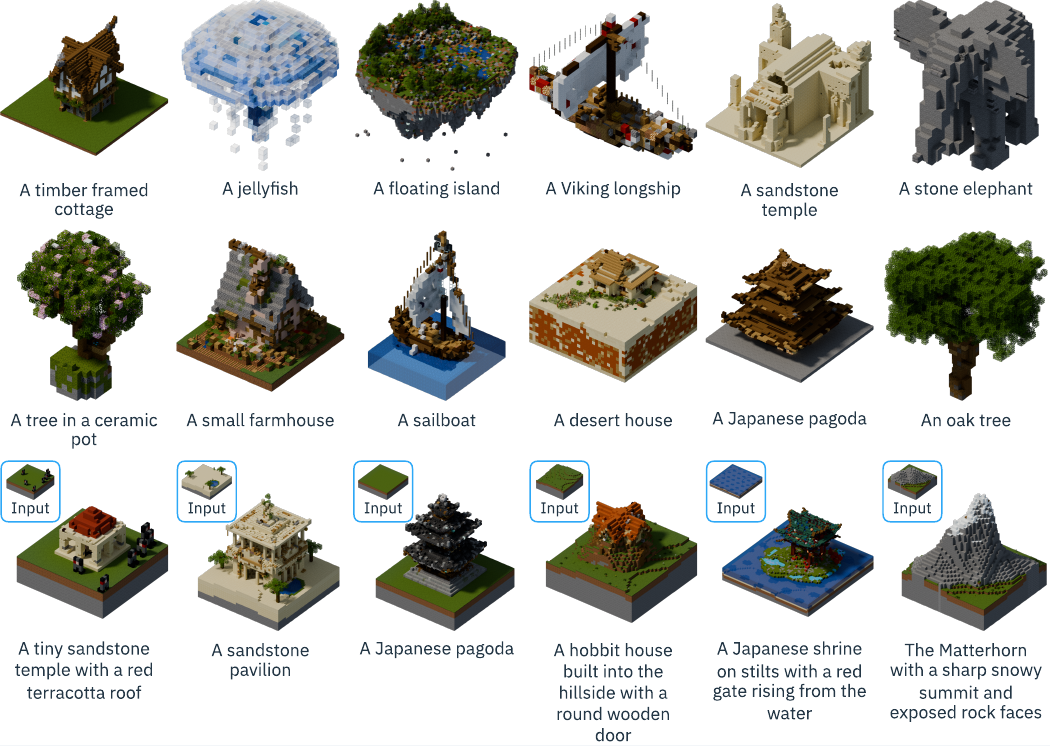}
    \par\vspace{8pt}
    \refstepcounter{figure}\label{fig:teaser}
    \parbox{\textwidth}{\small
        Figure~\thefigure. \teasercaption}
    \par\vspace{16pt}
}]
\fi

\begin{abstract}
\dirtflow{} generates and edits Minecraft structures from text and the surrounding blocks. The player selects a region and describes the desired change; the model produces valid game blocks within it and preserves the world outside it exactly. We adapt the pretrained 3D backbones of \trellis{} 1.0 to read block states and predict them directly, replacing its mesh and appearance decoders with a categorical readout. After training on Minecraft schematics using 6 L4 GPUs, the model generates recognizable houses and trees, completes partial structures, and adapts construction to existing terrain, but struggles with details and complex requests. In constructed tests, 53 of 96 generations make the required connections to existing blocks and preserve specified openings. Disabling the block-information channels in both stages reduces this to none. Material-stage conditioning also improves block choices during completion and repair. Our experiments trace some failures to the separation of geometry from materials and show continued gains in geometry reconstruction with more structure training.
\end{abstract}

\clearpage
\section{Introduction}
\label{sec:introduction}
A house on a hillside has to fit the slope. Extending an existing house requires matching its walls and preserving access through its doors. For a generative model to make such changes in Minecraft, it needs to read the surrounding world and produce valid game blocks. Each block includes properties that affect its appearance or behavior: an oak stair, for example, has an orientation and may be waterlogged.

We study text-guided editing within a player-selected region. The player chooses its location and dimensions and supplies a description, while the model observes the existing blocks inside and around the selection. This allows generation in empty space, construction within terrain, and completion or repair of an existing build through the same interface. Each operation changes a bounded part of a persistent world. The selection can vary in shape and size within the model's $64^3$ working canvas; it need not occupy the whole canvas.

Pretrained text-to-3D models already connect language with spatial structure. \trellis{} 1.0~\cite{xiangStructured3DLatents2025} first generates occupied grid locations, then features at those locations, which its decoders turn into meshes, Gaussians, or radiance fields. Starting from these weights lets us reuse its learned geometry and text conditioning. Minecraft requires a different output representation. Converting a generated mesh or radiance field to blocks would require inferring block types and properties from geometry and appearance, including distinctions such as stair orientation. We instead train the model to read and predict block states directly.

\dirtflow{} keeps both pretrained flow stages and trains them with expanded input layers. A new convolutional encoder supplies the structure flow with world context; the material flow receives observed block-state features at its sparse coordinates. We replace the asset decoders with a classifier over 29,669 legal block states. RePaint-style sampling maintains protected context, and we copy the exact protected block states back into the final output.

We train on Minecraft schematics with captions produced by a vision-language model, constructing editing tasks by hiding or removing parts of each build. We keep continuous flow matching so that both stages can start from the \trellis{} weights, and train each stage on 6 L4 GPUs. The resulting model produces recognizable houses and trees within existing terrain (Figure~\ref{fig:teaser}). Closer inspection often reveals inconsistent materials or missing requested details.

To test whether the model uses the surrounding world, we turn off the added channels that carry block information to either stage. This reduces its success at joining existing structures and its accuracy when completing or repairing a schematic. We also examine the dependence between the two stages. The material model cannot restore a block omitted by the structure stage; experimentally, these omissions also cause material errors elsewhere in the construction. Finally, we train the structure model for different durations at fixed model size. More training improves reconstruction of the reference geometry, with less consistent gains in judged appearance.

\section{Related work}
\label{sec:related}
\paragraph{Generating Minecraft builds.}
DreamCraft~\cite{earleDreamCraftTextGuidedGeneration2024} optimizes a quantized neural radiance field for each prompt, using image-diffusion guidance and losses on local block patterns. \dirtflow{} learns across builds and samples edits from the trained model without repeating that optimization for each request. Wor(l)d-GAN~\cite{awiszusWorldGANNaturalLanguageBasedPCG2023} learns from a single example world using continuous block embeddings, including embeddings derived from descriptions of block types. Terrain-Adaptive PCGML~\cite{vanderstaaijTerrainadaptivePCGMLMinecraft2024} trains volume-to-volume GANs to generate structures within supplied terrain, with block representations that include orientation. Dream-Cubed~\cite{merinoDreamCubedControllableGenerative2026} compares continuous and masked categorical diffusion for biome-conditioned Minecraft generation, and demonstrates completion and outpainting with fixed supplied blocks. These works establish in-game generation and world conditioning as existing directions. Our focus is the transfer of a text-conditioned 3D prior to editing with full Minecraft block-state inputs and outputs.

Other methods separate the occupied locations from their materials. Scaffold Diffusion~\cite{jungScaffoldDiffusionSparse2025} generates materials for a supplied occupancy grid. Voxel World Models~\cite{lewisVoxelWorldModels2026} generates occupied positions and materials autoregressively, so the number of sequential sampling steps grows with the number of voxels. The Envoxel demonstration~\cite{lewisEnvoxelLiveEnvironment2026} uses text and surrounding blocks for interactive completion. Luban~\cite{guoLubanBuildingOpenEnded2024} synthesizes Python CAD programs to design structures, converts them into Minecraft construction actions, and checks the results through visual and execution feedback. \dirtflow{} predicts a block grid directly inside the selected region, instead of modeling it as a sequence of construction actions.

\paragraph{Pretrained 3D generation and editing.}
\trellis{} 1.0~\cite{xiangStructured3DLatents2025} provides the two-stage architecture and pretrained weights used here. Its first flow generates occupied grid locations, and its second generates features at those locations for decoding into meshes, Gaussians, or radiance fields. It also supports regional editing through known-region replacement based on RePaint~\cite{lugmayrRePaintInpaintingUsing2022}. VoxHammer~\cite{liVoxHammerTrainingFreePrecise2025} improves source retention through inverted trajectories and cached attention. \trellis{}.2~\cite{xiangNativeCompactStructured2025} introduces the O-Voxel representation and new codecs for geometry and materials; its generators are conditioned exclusively on images. SeMo3D~\cite{sunSeMo3DUnifying3D2026} builds on that representation, learning to generate selected regions with clean context tokens; it requires image conditioning, with optional text and points. We use the text-conditioned \trellis{} 1.0 release and learn to condition both stages on a Minecraft world. Our final output consists of discrete block states, so protected blocks can be exactly restored without relying on reconstruction through an asset decoder.

\paragraph{Evaluating edits.}
An exterior view can conceal blocked doorways or disconnected parts of a structure. GenEval~\cite{ghoshGenEvalObjectfocusedFramework2023} motivates measuring individual requested properties, while EditHero~\cite{yuEditHeroBenchmarkLongHorizon2026} separates successful changes and preservation of the source. Minecraft level-generation work also tests explicit movement requirements~\cite{jiangLearningControllable3D2022}. We measure occupied cells and specified connections or openings, alongside visual judgments of the request and construction. To separate geometry and material errors, we supply reference occupancy to the material stage, as in semantic-scene diagnostics~\cite{zhangOctreeDiffusionSemantic2026}, then delete coordinates under controlled conditions. Our compute study follows the terminal-schedule matching used by Chinchilla~\cite{hoffmannEmpiricalAnalysisComputeoptimal2022}; it varies training schedule duration at one model size.

\begin{figure*}[!t]
    \centering
    \includegraphics[width=\textwidth]{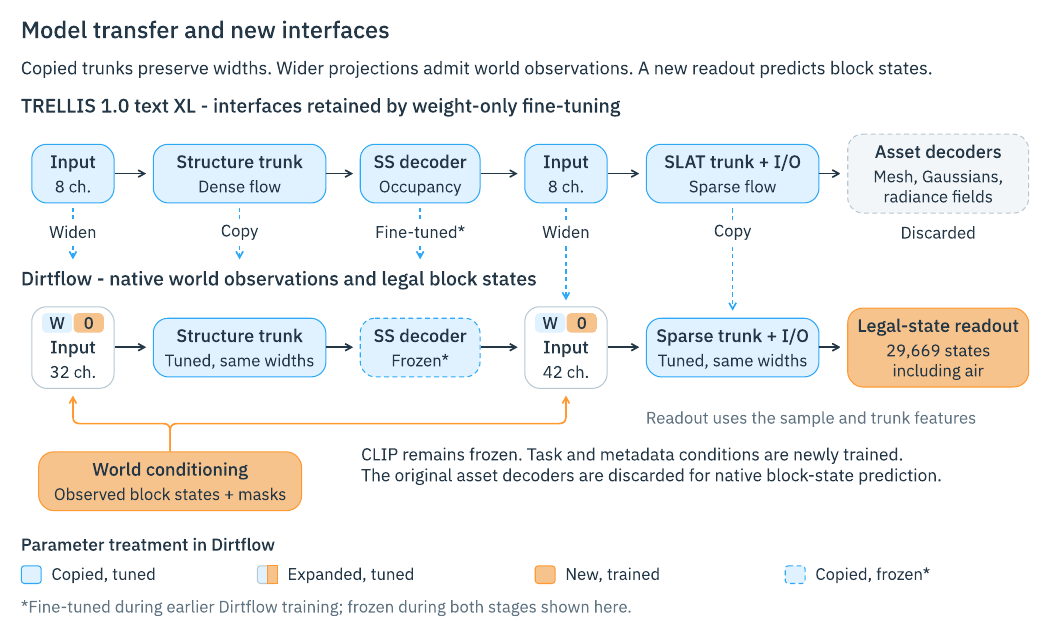}
    \caption{Adapting \trellis{} 1.0 for native world edits. Dashed vertical arrows mark transferred weights; both pretrained flows remain trainable. Expanded inputs keep the pretrained columns ($W$) and add zero-initialized columns ($0$) for world observations and self-conditioning. The structure decoder is adapted to Minecraft and stays frozen during flow training. Candidate selection after decoding fixes the coordinates passed to materials. A new categorical readout uses sampled vectors and conditioned network features to predict block states in place of the asset decoders.}
    \label{fig:architecture}
\end{figure*}

\section{Methodology}
\label{sec:method}
\dirtflow{} first generates the geometry of an edit, then assigns Minecraft block states to it (Figure~\ref{fig:architecture}). The structure stage proposes occupied cells; the material stage chooses a state at each of those cells and can discard proposed occupancy by assigning air. We build both stages on the text-conditioned XL flows of \trellis{} 1.0, retaining continuous flow matching so that we can start from their pretrained weights.

\subsection{A selected region within an observed world}
\label{sec:task}
The model receives a text prompt $p$ and a block-state grid $W$, together with an observation mask $O$ and an editable region $E$. We place the selection and its surrounding blocks on a $64^3$ canvas. A smaller selection occupies only part of this canvas, leaving room for context on each side; its dimensions and block scale are preserved.

A block state specifies both a type and its properties. Two oak stairs facing different directions, for example, have different geometry despite using the same material. We predict states directly from a vocabulary $\mathcal K$ of 29,669 legal Minecraft 1.21.11 states, including air. The returned edit contains only changed cells inside the selection:
\begin{equation}
    \begin{split}
        \Delta &= \{(x,\widehat W(x)):x\in E,\ \widehat W(x)\ne W(x)\},\\
        \widehat W(x) &= W(x), \qquad x\notin E.
    \end{split}
    \label{eq:edit}
\end{equation}
The second line is enforced by copying the supplied states outside $E$.

The observation mask records which cells the model has seen, including cells known to contain air. The edit mask records which cells it may change. In a repair task, for example, the model sees a damaged wall and can replace its surviving blocks or fill its gaps within the selection. Generation in empty space starts with an air-filled selection. Completion hides part of a structure, while repair removes some of its occupied cells. All these tasks use the same world representation.

\subsection{Conditioning the structure generator}
\label{sec:structure}
The structure flow generates geometry in the latent space of a variational autoencoder (VAE). The VAE encoder compresses a binary $64^3$ occupancy grid into an 8-channel $16^3$ latent, and its decoder reconstructs occupancy logits. We start from the \trellis{} occupancy VAE, fine-tune it on Minecraft occupancy, then freeze its weights and latent normalization statistics while training the structure flow. The flow learns to generate latents that this adapted decoder can turn into Minecraft geometry.

A new convolutional network encodes the observed world. Its 20 input channels contain occupancy and learned block-state embeddings alongside the observation and edit masks. Protected surroundings and old content inside the selection have separate channels because the latter may be replaced. The encoder produces 16 channels on the $16^3$ latent grid. Including block states gives the structure model access to materials: a pattern of occupied cells may not disambiguate whether it is extending stonework or foliage.

We concatenate these world features with the 8-channel noisy latent and an 8-channel estimate of the clean latent from the preceding denoising step (self-conditioning). The flow's input projection therefore grows from 8 to 32 channels. Its original columns retain their pretrained weights, while the added columns start at zero; all columns are trained. We keep the 28 Transformer blocks of width 1280 and their cross-attention to frozen CLIP text features~\cite{radfordLearningTransferableVisual2021}. Task and data-domain embeddings are added to the timestep embedding, together with projected caption and crop metadata. The supplement gives the channel order and initialization.

At inference, the structure flow starts from Gaussian noise and generates a latent for the VAE decoder. Editable cells with nonnegative decoded occupancy logits become candidate block locations; repair also keeps previously occupied editable cells. We call this coordinate set the candidate support. The material model processes these candidates together with nearby observed cells, including known air. Those context cells let it read the surrounding block states and distinguish an opening from an unobserved part of the world. We denote the combined sparse coordinate set by $S$.

\subsection{Predicting full block states}
\label{sec:materials}
At each coordinate in $S$, the material flow generates an 8D vector whose training target is a learned block-state embedding with unit row RMS. We keep the pretrained sparse convolutions and Transformer, including the $2^3$ spatial pooling and skip connections. The input grows from 8 to 42 channels to accommodate observed states and editable old content, along with neighbor-observation flags, occupancy confidence, and self-conditioning. Added projection columns again start at zero.

We replace the \trellis{} asset decoders with a classifier over Minecraft states. Reading states only from the sampled 8D vector would have this small representation carry every distinction in the vocabulary. Our readout also uses the material network's 256D features $h_x$, computed from the prompt and world context across the candidate locations. A two-layer MLP $q$ combines these features with the sampled vector $z_x$:
\begin{equation}
    \ell_{xk}=\frac{q([z_x,h_x])^\top a_k}{\sqrt{128}}+b_k+\gamma c_k.
    \label{eq:readout}
\end{equation}
Each class has its own 128D key $a_k$ and bias $b_k$. The keys are independent of the 8D flow targets, so the classifier can learn a larger representation for state distinctions without changing the flow dimensionality. The indicator $c_k$ marks states in the supplied world, including editable old content and air. Its learned coefficient $\gamma$ adds a shared logit offset for this palette while keeping other states available. We predict $\arg\max_{k\in\mathcal K}\ell_{xk}$. We have not ablated the individual contributions of these readout components.

An air prediction removes a candidate, and editable cells absent from $S$ are also set to air. Before optional postprocessing, the result therefore satisfies
\begin{equation}
    \{x\in E:\widehat W(x)\ne\mathrm{air}\}\subseteq S\cap E.
    \label{eq:support}
\end{equation}
The material model can delete an unwanted block by predicting air, but adding a missing block requires a coordinate at which to make a prediction. Once the structure stage has chosen its candidates, that choice is fixed throughout material generation. We retain this two-stage design to reuse both pretrained flows, and examine the consequences of missing coordinates in Section~\ref{sec:support}.

\subsection{Learning from Minecraft schematics}
\label{sec:training}
We train on a corpus of 469,571 captioned Minecraft schematics collected from external sources. A vision-language model describes multiview renders in five styles; 466,211 builds have all five captions. Heuristic and score filtering leave 412,069 Minecraft examples for each training stage. From these we construct generation, completion, repair, replacement, and material-assignment tasks, as described in the supplement. The captions describe whole schematics, so a training crop can omit an object or part named in its caption.

Structure training mixes Minecraft examples with geometry replay: voxelized meshes from TRELLIS-500K, whose share of training decreases from 30\% to 5\%. Replay retains examples from the upstream object domain during adaptation. The material stage uses only Minecraft states. Its coordinates come from target occupancy, sometimes with added patches of neighboring empty cells labeled as air. These patches teach it to discard excess candidates. Missing target cells, as can occur with generated geometry, are absent from its training tasks.

Both stages use conditional flow matching~\cite{lipmanFLOWMATCHINGGENERATIVE2023} along linear paths~\cite{liuFLOWSTRAIGHTFAST2023} between data and Gaussian noise. For a clean latent or embedding $z_0$, noise $\epsilon$, $\sigma=10^{-5}$, and $\alpha_t=\sigma+(1-\sigma)t$, the path and target velocity are
\begin{equation}
    z_t=(1-t)z_0+\alpha_t\epsilon,\qquad
    u=(1-\sigma)\epsilon-z_0.
    \label{eq:flow-path}
\end{equation}
We train the model to predict $u$ from $z_t$, time, and conditioning, drawing $t=\operatorname{sigmoid}(r)$ with $r\sim\mathcal N(1,1)$. Sampling follows the path in reverse, from noise at $t=1$ toward data at $t=0$. The structure loss assigns separate weights to the mean error inside and outside the latent edit; these weights are independent of the selection's size. Material training adds full-vocabulary cross-entropy on the estimated clean state and a term that discourages collapse of the learned embeddings. The supplement gives the losses and their reductions.

We train the stages separately on 6 L4 GPUs with distributed data parallelism, effective batch 6, and 8-bit AdamW. The selected structure checkpoint uses exponential moving average (EMA) weights at 340k updates. For materials, we use the directly optimized weights at 400k updates. These runs process 2.04M and 2.40M examples, respectively, counting repeated builds and crops. Both use self-conditioning and independent dropout of text and observations.

\subsection{Sampling and applying the edit}
\label{sec:inference}
We sample each stage with 30 uniform Euler steps and classifier-free text guidance of 5, retaining world observations in both guidance branches. After every material step, we overwrite protected context vectors with their known embeddings noised to the current time, following the overwrite operation in RePaint~\cite{lugmayrRePaintInpaintingUsing2022}. Once the model has predicted block states, we restore the exact protected states and return the changed cells in $\Delta$.

We evaluate the model's block predictions before applying rule-based placement corrections. The serving pipeline used for the demonstrations also applies rules for placement constraints, such as gravity and the matching halves of doors. The supplement specifies these rules and the sampling settings alongside the examples.

\section{Experiments}
\label{sec:experiments}
Our experiments examine how the model uses world context, how mistakes in geometry affect material prediction, and what improves with longer training.

\subsection{Evaluation setup}
\label{sec:setup}
The evaluation set contains 96 schematics from the dataset that were held out of adaptation training: 32 each for generation in empty space, completion, and repair. We generate two outputs for every input using different random seeds. These are internal evaluation sets; their construction and earlier use in validation are documented in the supplement.

For completion and repair, we compare the result with the original schematic. Occupancy intersection-over-union (IoU) divides the number of cells occupied in both by the number occupied in either, within the edit. We average the two generations for each schematic before averaging across schematics. Block-state accuracy also requires the block type and all its properties to match. The supplement reports 95\% bootstrap confidence intervals, computed by resampling input schematics and retaining both generations for each selected schematic.

For visual comparisons, GPT-6.1 Sol and Gemini 3.8 Flash receive the prompt and input world, followed by matched exterior, close, and cutaway views of two outputs. They assess whether each output matches the request, fits its surroundings, and has coherent construction, without seeing model identity or training budget. Their judgments are sensitive to presentation order: among comparisons with a decisive construction preference in both orders, Sol reverses its choice in 10/41 and Flash in 26/83. We report their preferences separately and use them as evidence about appearance. The supplement gives the full rubric and controls.

\begin{figure*}[t]
    \centering
    \iflatexml
        \includegraphics[width=\textwidth]{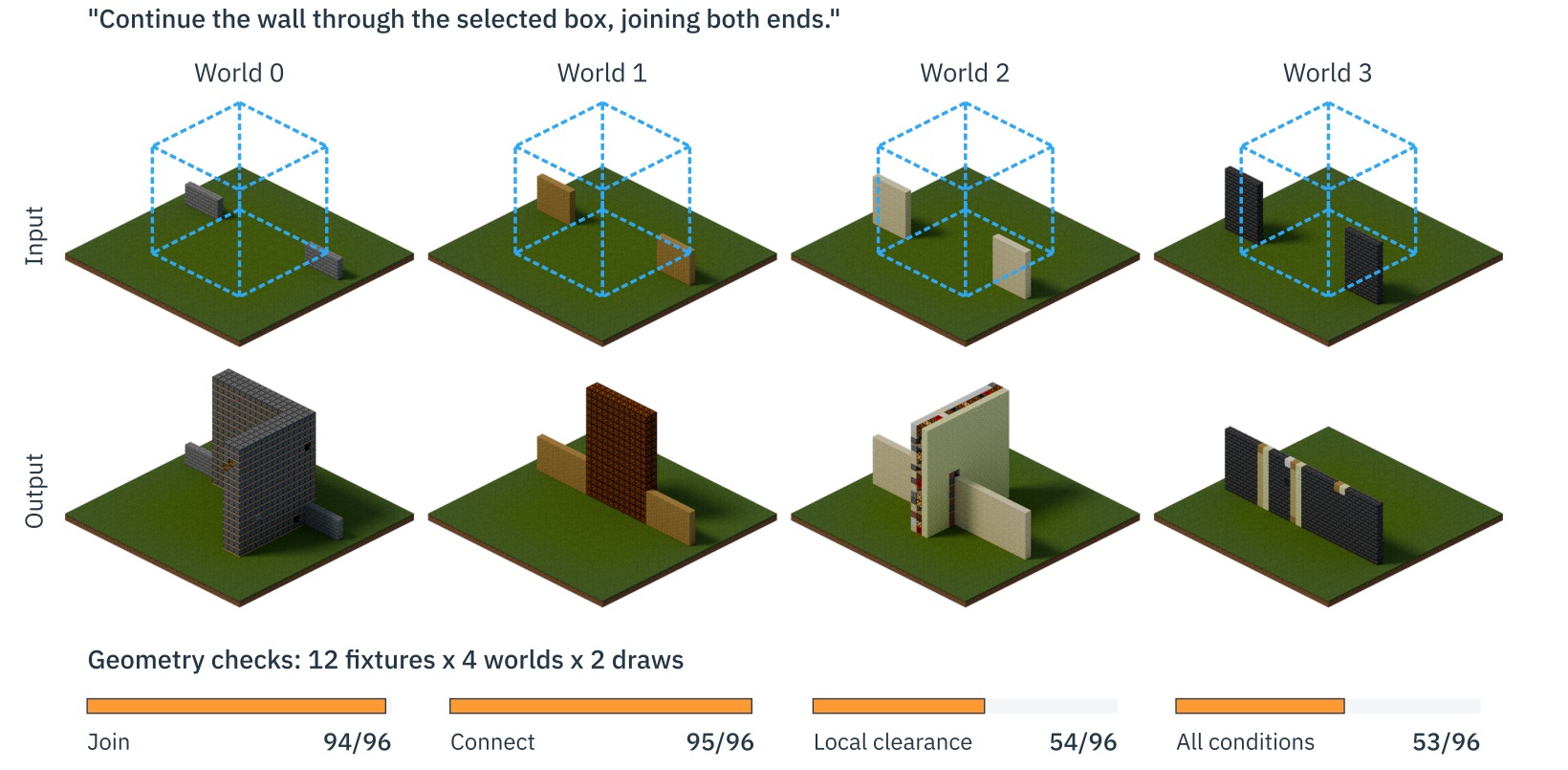}
    \else
        \includegraphics[width=\textwidth]{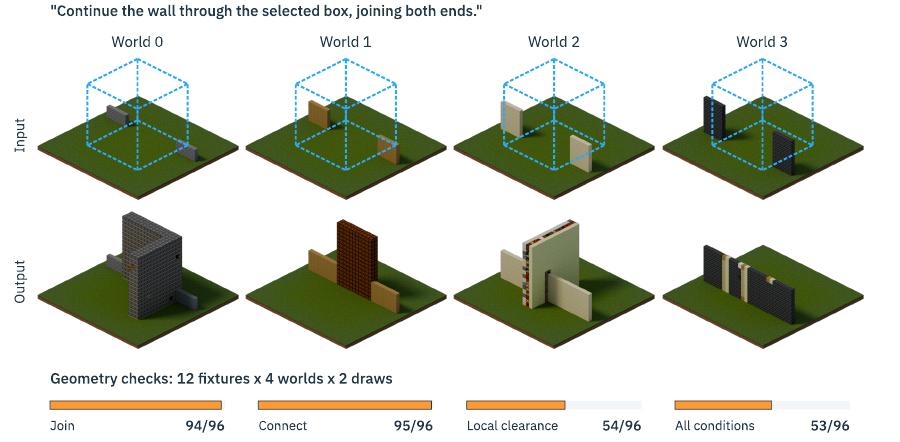}
    \fi
    \caption{One wall request in different worlds, with the same selection and generation seed. Blue dashed lines mark the selection. The generated wall follows changes in the height and material of the existing walls. The counts summarize the connection and opening tests across 12 constructions, each with 4 world variants and 2 generations.}
    \label{fig:context}
\end{figure*}

\subsection{Generation within an existing world}
\label{sec:context}
Figure~\ref{fig:teaser} shows builds generated in empty space, alongside construction within existing terrain. The model has learned recognizable forms and construction patterns, including roofs and branching trees. Some results are convincing at a glance, although closer views reveal inconsistent materials and missing details. The demonstrations are selected examples; the supplement includes a larger gallery and evaluation examples chosen without inspecting their quality.

Changing the surroundings also changes the generated construction. In Figure~\ref{fig:context}, the same wall request produces walls of different heights and materials to match the existing segments on either side. To test this more systematically, we construct 12 examples such as walls and bridges, each with four variants of the surrounding world. Two generations per variant give 96 attempts. We mark the cells at which the new construction should meet the existing blocks and the adjacent cells that should contain air. An attempt passes if it fills at least 80\% of the marked connection cells, leaves at least 80\% of the marked air cells empty, and connects two specified blocks on opposite sides of the selection through face-adjacent occupied cells. The connection check excludes the ground, which could otherwise provide a path around the generated structure.

The model fills the connection cells successfully in 94/96 attempts and connects the two sides in 95/96. It meets the empty-space requirement in only 54/96, with 53/96 passing all three checks. The common failure is excess construction around the join, including filled openings.

How much of this behavior comes from the added world conditioning? We turn off the channels that carry observed block information to the structure flow, the material flow, or both (Table~\ref{tab:conditioning}). Each disabled input uses the same empty condition encountered during training dropout. We keep the trained weights, prompt, and random noise fixed across comparisons. The edit masks and the operations that preserve protected blocks are unchanged, so the model must still generate within the same selection.

\begin{table}[t]
    \centering\small
    \caption{Turning world conditioning off in each stage of the trained model. Context counts outputs passing all connection and empty-space checks. Completion and repair measure the percentage of missing target blocks restored with the correct type and properties, averaged over 32 schematics with 2 generations each. A block that is still missing counts as incorrect.}
    \label{tab:conditioning}
    \begin{tabular}{@{}lrrr@{}}
        \toprule
        World conditioning & Context & Completion & Repair \\
        \midrule
        Both stages & 53/96 & 43.43 & 60.95 \\
        Structure only & 53/96 & 28.46 & 31.40 \\
        Materials only & 3/96 & 17.93 & 27.96 \\
        Neither & 0/96 & 10.84 & 13.15 \\
        \bottomrule
    \end{tabular}
\end{table}

With world conditioning in both stages, 53/96 attempts succeed, compared with 0/96 when it is disabled in both. Conditioning only the structure stage gives the same 53 successes. The structure flow has already determined the candidate geometry, and the material flow mainly changes block states within it, so the geometric result depends mostly on the first stage. Conditioning only the material stage yields 3 successes.

The material input matters for choosing the blocks. With the same candidate geometry, turning off material-stage world conditioning reduces the proportion of missing blocks restored with the correct state from 43.43\% to 28.46\% in completion, and from 60.95\% to 31.40\% in repair. The supplement specifies which channels are disabled and reports the uncertainty estimates and additional measurements.

Detailed instructions can still fail even with correct geometry. In a fixed 360-cell roof, we ask for north-facing oak stairs, then the same with south-facing stairs. Both requests produce 120 oak stairs, but none faces the requested direction. Providing the roof shape is therefore insufficient to obtain the requested stair orientation.

\subsection{Material errors from incomplete geometry}
\label{sec:support}
We first count how many missing blocks can be traced to the structure stage. Across two generations for each of 16 completion and repair inputs, reconstructing the references would require 16,620 new blocks. The structure stage omits 3,328 of these locations; the material stage removes another 20 by predicting air. Almost all missing blocks in this comparison are already absent before the material prediction.

Missing geometry can also affect the choice of materials elsewhere. To isolate this effect, we run the material model on reference occupancy, then repeat after deleting about 20\% of the cells that need to be added. One deletion pattern scatters the omissions randomly and the other concentrates the same number around one location. We give each coordinate the same noise in both runs and compare block-state predictions only where both versions have a candidate cell.

Across 24 completion and 24 repair inputs, random deletion lowers block-state accuracy by 7.35 and 3.02 percentage points, respectively, compared with complete reference geometry. Concentrating the deletions gives 3.74 points higher accuracy than scattering them for completion, and 1.66 points higher for repair. The supplement shows the deletion patterns and gives uncertainty estimates for each comparison. The material model is sensitive to the placement of missing blocks, even when their number is unchanged. It was trained on complete target shapes with added air cells; training on incomplete or generated geometry would test whether this sensitivity can be reduced.

\begin{figure*}[t]
    \centering
    \includegraphics[width=\textwidth]{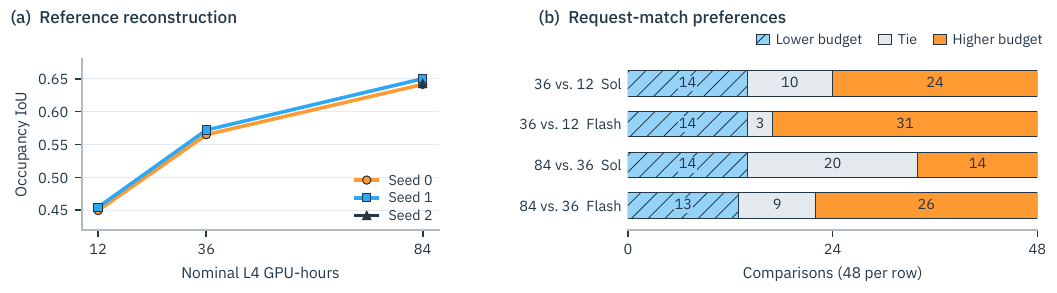}
    \caption{Structure training at fixed model size. Left: occupancy IoU on 64 completion/repair inputs sampled twice. Each point is a separately trained model with a learning-rate schedule fitted to its budget; lines connect runs with the same training seed. Right: request-match preferences after applying the fixed material model, using 24 inputs and 2 training seeds. Each bar includes all 48 comparisons, ties included. Numerical results and uncertainty intervals are in the supplement.}
    \label{fig:compute}
\end{figure*}

\subsection{Longer structure training}
\label{sec:compute}
We train the same structure architecture from its pretrained initialization for 12, 36, and 84 L4 GPU-hours, using a global batch of six. The training data and objective are the same for each run. We also keep the optimizer settings fixed, but fit the learning-rate schedule to each duration: warmup takes the first 5\% of training, and decay reaches its final rate at the end. We repeat all three budgets with two training seeds and train a third seed at 84 GPU-hours.

Reference reconstruction improves at every budget (Figure~\ref{fig:compute}). For the two seeds trained at all budgets, mean occupancy IoU rises from 0.449/0.455 at 12 GPU-hours to 0.565/0.572 at 36 and 0.641/0.650 at 84. The third 84-hour run reaches 0.643. For comparison, the main model's 340k-update structure checkpoint reaches 0.722 on the same completion and repair set. Its final block output, after the 400k-update material model, reaches 0.724.

The corresponding visual gains are less consistent. We apply the fixed material model to 24 evaluation inputs under both training seeds, giving 48 comparisons for each budget increase. For request match, Sol prefers 36 over 12 GPU-hours in 24/48 pairs, prefers 12 in 14, and ties 10; Flash favors 36 in 31/48. At 84 versus 36, Sol has 14 preferences in either direction and 20 ties, while Flash favors 84 in 26/48. Both judges favor the first increase more consistently. At the later increase, better reconstruction of the reference shape does not consistently translate into a visibly better result.

\subsection{Training resources}
\label{sec:resources}
The main model was trained using 6 L4 GPUs for each stage. Structure training processed 2.04M examples and material training 2.40M, about 50 and 43 times fewer, respectively, than the 102.4M in the published \trellis{} XL recipe~\cite{xiangStructured3DLatents2025}. These are counts of training examples presented to the model, including repeated schematics and crops. The supplement gives the training settings.

\section{Limitations and future work}
\label{sec:limitations}
\dirtflow{} has learned useful construction patterns from Minecraft schematics. Houses and trees often have a coherent overall shape, and the model can adapt them to an existing world. The quality is less consistent at the level of individual blocks: materials can be patchy, openings can be filled, and requested details can be absent. Longer prompts that combine several objects or relationships are also difficult in qualitative use.

One direction for improving this is better supervision. We train on crops described by captions of the whole schematic, which can ask the model to generate something outside its view. Captioning the actual crops would remove this mismatch. More careful filtering and using data from full Minecraft maps could also provide examples of structures in broader surroundings than the current schematic collection. Longer training may also improve results, but our compute budget limited how far we could explore this.

The two-stage architecture creates a further constraint. Material prediction begins after the candidate locations have been chosen, so a missing part of a roof cannot be restored at that stage. Training with generated geometry could help the material model cope with imperfect inputs. Allowing geometry and block states to change together would go further, giving the model a way to add missing blocks as well as remove excess ones. Categorical diffusion is a promising alternative, especially for predicting state properties such as orientation.

Our measurements use internal evaluation sets and a small number of training runs. The world-conditioning experiment tests the channels in one trained model; comparing different conditioning architectures would require training them. Automated visual judgments are sensitive to presentation order. Broader evaluation would also need to test sequences of edits, where errors from one generation are context for the next.

\ifdefined\ReviewVersion\else\balance\fi
\section{Conclusion}
\label{sec:conclusion}
\dirtflow{} adapts a pretrained text-to-3D backbone to generate and edit native Minecraft blocks. We train the \trellis{} flows to read the surrounding world through expanded inputs and replace its asset decoders with a block-state classifier. With 6 L4 GPUs for training, this produces recognizable structures that follow the player's prompt and existing construction.

The experiments show how the two stages use that context: structure conditioning helps join existing geometry, while material conditioning improves block choices. They also expose the cost of committing to geometry first, since omitted cells affect material predictions as well as leaving holes. A next version can build on this result with better-grounded captions and an architecture that can revise geometry during material generation. Beyond individual selections, a system could take a request such as ``build a city'', choose where to make each edit, and use successive generations to construct it within the same world.

\clearpage
\ifdefined\ReviewVersion\else\nobalance\fi
\section*{LLM Usage Statement}
The authors take full responsibility for all content, including AI-assisted work. OpenAI GPT, Anthropic Claude and Google Gemini provided reviewer-style manuscript feedback. AI tools refined author-produced text, visuals, and research ideas. OpenAI Codex assisted with related work, implementation, experiments, and data preparation and annotation; some uses involved autonomous multi-step tasks. Gemma generated training captions and quality scores; GPT-6.1 Sol and Gemini provided visual judgments.

{\small
    \bibliographystyle{template/ieeenat_fullname}
    \bibliography{references}
}

\ifdefined\ReviewVersion\else
    \setcounter{dbltopnumber}{2}
    % Shared by the public manuscript and the standalone supplement.
% Source map: README.md, supplementary evidence map.
\clearpage
\appendix
\raggedbottom
\makeatletter
\setlength{\@fptop}{0pt}
\setlength{\@fpsep}{16pt}
\setlength{\@fpbot}{0pt plus 1fil}
\setlength{\@dblfptop}{0pt}
\setlength{\@dblfpsep}{16pt}
\setlength{\@dblfpbot}{0pt plus 1fil}
\makeatother
\setcounter{figure}{0}
\setcounter{table}{0}
\setcounter{equation}{0}
\renewcommand{\thefigure}{S\arabic{figure}}
\renewcommand{\thetable}{S\arabic{table}}
\renewcommand{\theequation}{S\arabic{equation}}
\twocolumn[{\begin{minipage}{\textwidth}
    \centering
    {\Large\bfseries Dirtflow: supplementary material\par}
    \medskip
\end{minipage}\par}]

Sections~\ref{sec:supp-method} and~\ref{sec:supp-data} give the architecture and training details. The evaluation protocol and additional results follow in Sections~\ref{sec:supp-evaluation}-\ref{sec:supp-compute}, with training resources, design alternatives, and examples in Sections~\ref{sec:supp-resources}-\ref{sec:supp-examples}.

\section{Representation and architecture}
\label{sec:supp-method}

\subsection{World state and observed information}
The model receives a block-state grid $W$ on a $64^3$ canvas, with an observation mask $O$ and an edit mask $E$. We write the target grid as $Y$ when one is available. The selection and its surroundings can occupy only part of the canvas. Cells outside the observed region are stored as zero, so the grid alone cannot distinguish them from known air. We use $O$ to record which cells have been seen and $E$ to mark where the model may make changes. For example, the remaining wall blocks in a repair input are visible to the model and may be replaced within the selection.

The input registry contains 48,407 block-state descriptions collected from the source data and game schema. Some descriptions omit properties; others refer to states absent from Minecraft 1.21.11, such as blocks from unsupported mods or game versions. We fill missing properties with game defaults where possible and map unsupported states to an unknown identifier. The output vocabulary contains only legal Minecraft 1.21.11 states: 29,669 classes after merging the game's three air variants. Targets without a legal output class are excluded from the material loss. We keep a copy of the original input states to restore the world outside $E$, including any unsupported states and air variants. Unobserved cells are zeroed before embedding lookup and masked out of the world features.

Minecraft arrays are indexed as $[x,y,z]$, with $y$ up, whereas the pretrained TRELLIS models use $z$ up. We align the input with their coordinate system through the rotation
\begin{equation}
    (x,y,z)\longmapsto(x,63-z,y).
\end{equation}
We apply the inverse rotation to return predictions to Minecraft coordinates. When augmenting training builds by rotation or reflection, we also transform directional block properties: rotating a staircase changes both the positions and the facing of its stairs.

For cropped training and evaluation tasks, the selection contains at most 10,000 cells and spans at most 58 cells along any axis. We sample the context margin uniformly from the values in $\{3,5,8\}$ that fit around the selection within the $64^3$ canvas. Whole-object training fits the complete build into the canvas, as described in Section~\ref{sec:supp-data}. At inference, the serving interface accepts any selection that fits with its context. The material model reads up to 8,192 observed context cells, including air, chosen by increasing Chebyshev distance from the selection with ties broken in $x,y,z$ order.

\subsection{Weight transfer and new interfaces}
We initialize both flow backbones from the text-conditioned XL release of \trellis{} 1.0~\cite{xiangStructured3DLatents2025}. Each has 28 Transformer blocks of width 1280, with 16 attention heads and an MLP expansion ratio of 4. We retain the frozen CLIP ViT-L/14 text encoder and the cross-attention layers that read its 768D token features. The occupancy VAE has convolutional widths 32, 128, and 512 at resolutions $64^3$, $32^3$, and $16^3$, respectively, and encodes occupancy into 8 channels on the $16^3$ grid. Before flow training, we fine-tune the codec on Minecraft occupancy for 30k updates. We then freeze the VAE and its channelwise latent mean and standard deviation. Structure-flow training uses latents from this fine-tuned VAE as targets.

For materials, we retain the sparse flow's convolutional input/output paths and skip connections (Table~\ref{tab:supp-transfer}), and replace the asset decoders with a block-state classifier. The structure context encoder and material flow each learn their own 8D block-state embeddings.

\begin{table*}[t]
    \centering\small
    \begin{tabularx}{\textwidth}{@{}p{0.22\textwidth}Yp{0.22\textwidth}@{}}
        \toprule
        Component & Weight origin or initialization & Training \\
        \midrule
        CLIP text encoder & Pretrained ViT-L/14 & Frozen in both stages \\
        Occupancy VAE and normalization & TRELLIS VAE adapted to Minecraft occupancy & Frozen during structure-flow training \\
        Structure flow & Text-XL trunk; 8 copied input columns, 24 new zero columns & Adapted in Stage 1 \\
        World context encoder & New convolutional encoder, widths 32/64/128; block-state embedding & Trained in Stage 1 \\
        Material flow & Text-XL sparse trunk and convolutional paths; 8 copied input columns, 34 new zero columns & Adapted in Stage 2 \\
        Task/domain and metadata conditions & New embeddings and projections; zero-initialized conditioning outputs at transfer & Trained with the corresponding flow \\
        Material embeddings and readout & Block-state embedding targets; new query MLP, independent 128D keys, class bias and palette coefficient & Trained in Stage 2 \\
        TRELLIS asset decoders & Mesh, radiance-field and Gaussian decoders & Discarded \\
        \bottomrule
    \end{tabularx}
    \caption{Parameter initialization and training. We train the structure stage first and keep it fixed while training materials.}
    \label{tab:supp-transfer}
\end{table*}

\begin{figure*}[t]
    \centering
    \includegraphics[width=\textwidth]{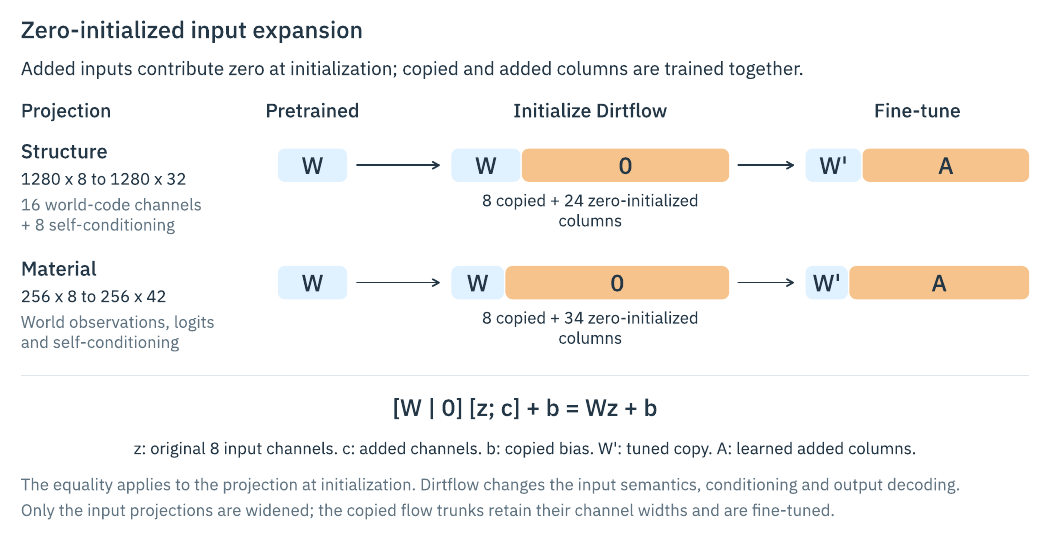}
    \caption{Expanded input projections. The original 8 columns and bias are copied from TRELLIS; the added columns are initialized to zero. All columns are trained. The equation shows the projection's output at initialization.}
    \label{fig:expansion}
\end{figure*}

\subsection{World-conditioning features}
We encode the protected surroundings and the old blocks inside the selection in separate channels, using masks $K=O\land\neg E$ and $B=O\land E$. For a repair task, $K$ selects the untouched surroundings and $B$ selects the damaged part of the build. Each contributes an occupancy channel and masked block-state embeddings. We also provide the masks themselves, including at observed air cells. Table~\ref{tab:supp-channels} lists the channels in their input order.

The dense context encoder maps 20 input channels to 16 channels at $16^3$ resolution. We concatenate these features with the noisy 8-channel latent and 8 self-conditioning channels to form the structure flow's 32-channel input. Each material token has 42 channels, including 6 binary flags that record whether its neighbors have been observed. Their order is $-x,+x,-y,+y,-z,+z$ in Minecraft coordinates; a neighbor outside the canvas has flag zero. We add task and domain embeddings to the timestep embedding, along with projections of caption style, quality score, and a flag for cropped examples.

\begin{table*}[t]
    \centering\small
    \begin{tabularx}{\textwidth}{@{}lp{0.28\textwidth}Y@{}}
        \toprule
        Channels & Feature & Definition \\
        \midrule
        \multicolumn{3}{@{}l}{Dense world encoder: 20 channels} \\
        0 & Protected occupancy & $K(x)\,\mathbf1[W(x)\ne\mathrm{air}]$ \\
        1-8 & Protected state embedding & $K(x)\,e_{\mathrm{ctx}}(W(x))$ \\
        9 / 10 & Edit / observation masks & $E(x)$ / $O(x)$ \\
        11 & Old editable occupancy & $B(x)\,\mathbf1[W(x)\ne\mathrm{air}]$ \\
        12-19 & Old editable embedding & $B(x)\,e_{\mathrm{ctx}}(W(x))$ \\
        \midrule
        \multicolumn{3}{@{}l}{Sparse material flow: 42 channels} \\
        0-7 & Noisy flow state & 8D $z_t(x)$ \\
        8-15 / 16 & Protected embedding / flag & $K(x)e(W(x))$ / $K(x)$ \\
        17 / 18 & Occupancy confidence / validity & Standardized candidate logit / editable-candidate flag \\
        19-26 & Self-conditioning & Detached clean estimate; zero when absent \\
        27-34 / 35 & Old embedding / validity & $B(x)e(W(x))$ / $B(x)$ \\
        36-41 & Neighbor observations & Six face-neighbor observation flags \\
        \bottomrule
    \end{tabularx}
    \caption{Input channels, indexed from zero. The confidence-validity flag is one at editable candidates, including material-only inputs, and zero at protected context. The confidence feature in channel 17 is set to zero during sampling.}
    \label{tab:supp-channels}
\end{table*}

\begin{figure*}[t]
    \centering
    \includegraphics[width=\textwidth]{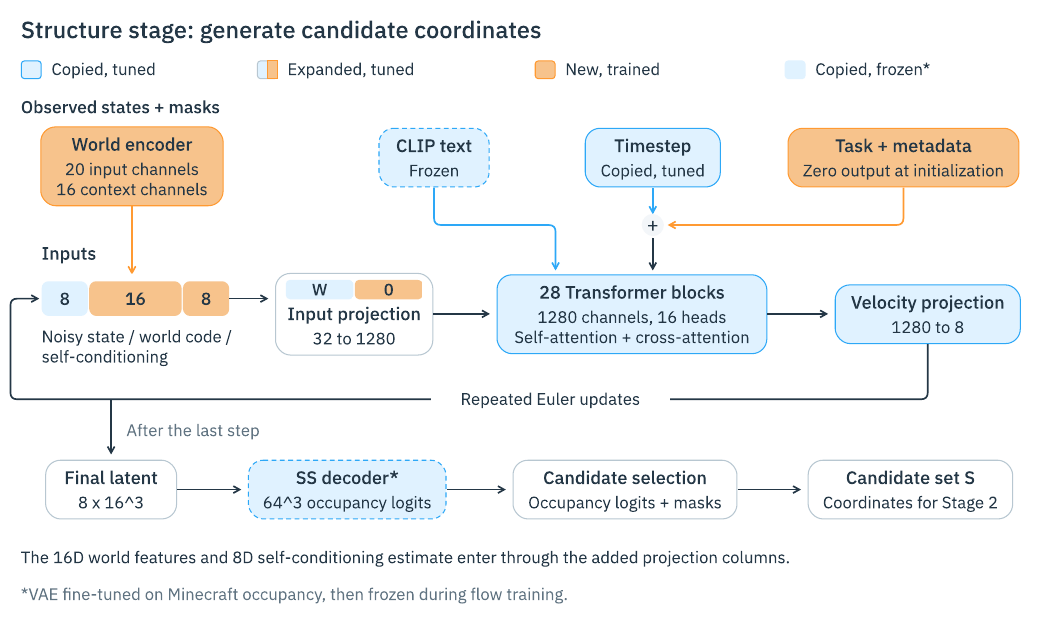}
    \caption{Structure sampling. A convolutional encoder reads the observed blocks and masks. The flow generates a latent, which the frozen VAE decoder converts to occupancy logits. Editable cells with nonnegative logits become candidates for material prediction. Repair also keeps occupied cells already present inside the selection.}
    \label{fig:structure-detail}
\end{figure*}

\subsection{Material flow and categorical readout}
The material flow projects each 42-channel token to 256 channels and processes it with sparse residual convolutions. It then pools active cells within $2^3$ neighborhoods for the width-1280 Transformer. Unpooling returns to the original sparse coordinates, with skip connections from the input path. The final convolutional features $h_x\in\mathbb R^{256}$ feed both the 8D velocity projection and the categorical readout.

Given a sampled vector $z_x\in\mathbb R^8$, the readout computes
\begin{align}
    q_x &= A_2\operatorname{SiLU}(A_1[z_x,h_x]+d_1)+d_2,\\
    \ell_{xk} &= 128^{-1/2}q_x^\top a_k+b_k+\gamma c_k.
    \label{eq:supp-readout}
\end{align}
The query MLP has hidden width 256 and output width 128. The class keys $a_k\in\mathbb R^{128}$ are independent trainable parameters, initialized from a unit Gaussian. The classifier has 128 dimensions for distinguishing block states, while the flow keeps its pretrained 8D output. The features $h_x$ also give the classifier direct access to the network's final activations after processing the prompt and surrounding blocks. The indicator $c_k$ is one for classes observed in the input world, including editable old content, and always includes air. A learned scalar $\gamma$ adds the same logit offset to all these classes. We choose the state with the highest logit over all 29,669 classes.

The material model predicts only at the chosen coordinates, which we call its support. Inside the edit, all other cells are set to air. A candidate can also become air through the classifier. For material-only tasks, we use the supplied occupied coordinates and exclude air from the classifier's choices to keep the shape fixed.

\begin{figure*}[t]
    \centering
    \includegraphics[width=\textwidth]{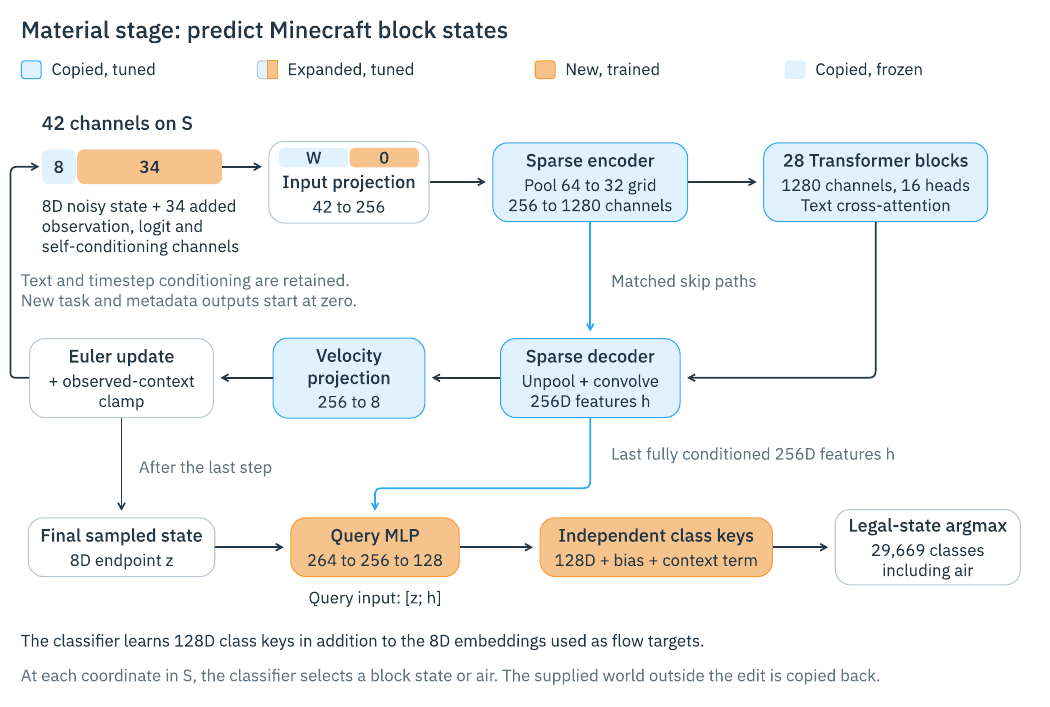}
    \caption{Material sampling. At each candidate coordinate, the classifier combines the sampled 8D vector with the sparse network's final features to predict a block state. After classification, we copy the original states outside the edit back into the output.}
    \label{fig:material-detail}
\end{figure*}

\subsection{Sampling procedure}
Both stages start from Gaussian noise at $t=1$ and integrate toward data at $t=0$ with 30 uniform Euler updates. Text guidance is
\begin{equation}
    v_{\mathrm{cfg}}=v_{\varnothing,W}+5(v_{p,W}-v_{\varnothing,W}),
\end{equation}
Here $p$ is the prompt and $\varnothing$ is the empty text condition; both predictions use the observed world $W$. The self-conditioning input is the previous step's estimate of the clean latent or block embedding, starting from zero on the first step.

We first select editable candidates from the decoded occupancy logits at threshold zero. For repair, we add previously occupied editable cells. We then add nearby observed context and construct the material features. Material training uses target geometry, with a constant occupancy-confidence feature at editable candidates. We use the same value during sampling: zero after standardization. The candidate-validity flag remains one.

After each material Euler update, we overwrite protected tokens with their known embeddings noised to the new time along the training probability path. This uses the known-region overwrite operation from RePaint~\cite{lugmayrRePaintInpaintingUsing2022}. At the last step, the readout takes the integrated $z_0$ and the fully conditioned trunk features computed at $t=1/30$. We then restore protected discrete states, including those omitted from sparse computation.

For the experiments, we store parameters and positions in FP32 and run denoisers under BF16 autocast, with the guidance branches evaluated sequentially. Checkpoint comparisons use BF16-rounded weight exports. We score block predictions before the serving pipeline's placement rules, which adjust gravity-affected blocks, attachments, paired blocks such as doors, and fluids. The demonstrations use these rules and evaluate guidance branches in one batch.

\section{Data and training}
\label{sec:supp-data}

\subsection{Schematic collection and captions}
The dataset contains 469,571 captioned Minecraft builds from 20 external sources, stored as block-state grids. These are schematics and extracted regions rather than complete Minecraft maps. We render each build from four views at $1024\times1024$ pixels per view and caption the contact sheet with \path{cyankiwi/gemma-4-26B-A4B-it-AWQ-4bit} at temperature zero. The model writes factual sentences, evocative prose, noun-phrase tags, structured attributes, and second-person descriptions; 466,211 builds have all five styles.

Filtering leaves 412,069 Minecraft builds for each training stage. Before constructing tasks, we group related schematics and assign whole groups to the training or validation split. The grouping uses shared source or creator information, duplicate records, horizontal symmetries of occupancy, and coarse occupancy matches between builds of the same size.

The captioning model also assigns quality scores. We used two model revisions, and the second scored the same builds about one point higher on average. We therefore weight examples by their score percentile within each revision. Half of sampling follows the observed data distribution and half uses broad build categories inferred from agreement between captions. We cap importance weights at four times their median and limit unmodified-terrain targets to 10\%.

Captions describe whole schematics, while editing tasks often use crops. A caption can name a tower or tree that is outside the training view. We retain the whole-build description alongside facts extracted from the crop, without generating a new visual caption for that crop.

For geometry replay, we mix in 235,264 voxelized meshes from TRELLIS-500K during structure training. These keep the model training on examples from the original object domain as it learns Minecraft geometry. An embedding tells the model which dataset each example comes from. Replay accounts for 30\% of examples over the first 15\% of training, then decreases along a cosine schedule to 5\%. Material training uses only Minecraft targets.

\subsection{Constructing editing tasks from complete builds}
We construct editing tasks from complete builds by removing or replacing blocks, then train the model to recover the original. Completion clears a box inside a build. Repair removes each occupied cell inside the edit independently with probability 0.5. Replacement fills the selection with content from another schematic. Scratch generation starts with an empty selection, either in empty space or above supplied ground. For material-only tasks, we keep the target shape and replace all its editable block states with one legal state. Table~\ref{tab:supp-tasks} gives the task probabilities.

Whole-object examples keep the complete build in view. We trim empty outer planes and, if necessary, shrink the build by a common scale factor to fit the training box. Occupied source cells are mapped into occupied output cells; when several source cells map to one output cell, only one block state can be retained. Thin features can merge and openings can close during this resampling.

Half of the Minecraft examples presented to the structure model use whole builds fitted within $58^3$ cells. Whole-object examples in the ordinary task mixture must also fit a box of at most 10,000 cells. Before filtering, about 56\% of the collected builds fit the per-axis limit without rescaling, and about 29\% fit both limits. Cropped editing tasks preserve the original block scale.

\begin{table}[t]
    \centering\small
    \begin{tabular}{@{}lrr@{}}
        \toprule
        Task & Structure & Materials \\
        \midrule
        Scratch in empty space & 0.25 & 0.25 \\
        Scratch with ground & 0.25 & 0.25 \\
        Completion & 0.25 & 0.20 \\
        Replacement & 0.15 & 0.15 \\
        Repair & 0.10 & 0.05 \\
        Material-only & 0 & 0.10 \\
        \bottomrule
    \end{tabular}
    \caption{Task probabilities for the Minecraft editing mixture. Structure training also samples geometry replay and whole builds on the larger $58^3$ region described in the text.}
    \label{tab:supp-tasks}
\end{table}

Material training uses the target's occupied coordinates. In half of the examples other than material-only tasks, we also add patches of adjacent empty cells and train the classifier to predict air there. These patches are face-connected and stay within two cells of target occupancy. We draw their size uniformly from 5-25\% of the occupied count, up to 1,024 cells, and choose their locations using a Gaussian-smoothed random field with standard deviation 1.5 cells. All target-occupied coordinates are retained. The model trains on these augmented reference shapes; it first encounters generated or incomplete geometry at inference.

\subsection{Flow and classification losses}
Both flows learn the velocity along a linear interpolation from the target representation at $t=0$ to Gaussian noise at $t=1$~\cite{lipmanFLOWMATCHINGGENERATIVE2023,liuFLOWSTRAIGHTFAST2023}. For clean state $z$, Gaussian noise $\epsilon$, and $\sigma=10^{-5}$, we use
\begin{align}
    a(t)&=\sigma+(1-\sigma)t,\\
    z_t&=(1-t)z+a(t)\epsilon,\\
    v^*&=(1-\sigma)\epsilon-z,\\
    \widetilde z&=(1-\sigma)z_t-a(t)v_\theta(z_t,t).
    \label{eq:supp-path}
\end{align}
Each example draws one time $t=\operatorname{sigmoid}(u)$, $u\sim\mathcal N(1,1)$, and passes $1000t$ to the flow. For structure, $z$ is the normalized codec latent of target occupancy. For materials, it is the target state's learned embedding, normalized to unit row RMS. The clean estimate $\widetilde z$ supplies self-conditioning and the input used to train the categorical readout.

For structure training, we max-pool $E$ from $64^3$ to $16^3$, then dilate it by two latent cells to account for the decoder's receptive field. Call this latent edit mask $M$, and write the velocity error as $r_x=\|v_\theta(x)-v^*(x)\|^2/8$. An example containing both edit and context cells has loss
\begin{equation}
    L_1=0.7\frac{\sum_{x\in M}r_x}{|M|}
        +0.3\frac{\sum_{x\notin M}r_x}{|M^c|}.
\end{equation}
If either group is empty, the other receives unit weight. We average the resulting losses across examples.

For materials, $V_x$ indicates a valid categorical target. We use weight $w_x=V_x$ on editable tokens and $w_x=0.3V_x$ on protected context, reducing both velocity MSE and full-vocabulary cross-entropy within an example as
\begin{equation}
    \overline f=\frac{\sum_x w_x f_x}{\sum_x w_x}.
\end{equation}
An empty denominator contributes zero. An example with no editable tokens also contributes zero to both terms, but remains in the batch denominator. We evaluate cross-entropy using Equation~\ref{eq:supp-readout} on $\widetilde z$ and the conditioned trunk features from that call. Its softmax includes every legal class; chunked computation limits memory use.

At presentation count $n$, the material objective for each example is
\begin{align}
    L_2&=\overline r+\lambda(n)\omega(t)\overline{\mathrm{CE}}+10^{-3}U,\\
    \lambda(n)&=0.5\min(n/40{,}000,1),\qquad
    \omega(t)=\frac{1-t}{\mathbb E[1-t]}.
\end{align}
We apply the time weight after averaging cross-entropy over tokens. It gives larger weight to predictions nearer the clean endpoint. For the set $P$ of distinct valid target embeddings in the example, the regularizer is
\begin{equation}
    U=\log\frac{\sum_{k\ne l\in P}\exp(-2\|e_k-e_l\|^2)}{|P|(|P|-1)}.
\end{equation}
We sample at most 512 rows for this term and set it to zero when there are fewer than two rows or no editable tokens. It discourages the learned targets from collapsing under velocity regression.

\subsection{Optimization and selected checkpoints}
Table~\ref{tab:supp-training} gives the optimizer settings and schedules. We train each stage with distributed data parallelism on 6 L4 GPUs at global batch 6, with one example per GPU and no gradient accumulation. Text and observations are independently dropped with probability 0.1, while task and domain conditions remain. Caption style has dropout probability 0.5. For half the examples, a preliminary call without gradients produces the detached clean estimate used for self-conditioning.

\begin{table*}[t]
    \centering\small
    \begin{tabularx}{\textwidth}{@{}Ylll@{}}
        \toprule
        Setting & Selected structure & Selected materials & Budget-study structure \\
        \midrule
        Global batch & 6 & 6 & 6 \\
        Total examples processed & 2,040,000 & 2,400,000 & 18,240 / 56,040 / 130,440 \\
        Warmup (examples) & 8,000 & 8,000 & 5\% of horizon \\
        Peak held until & 20\% of horizon & 70\% of horizon & 20\% of horizon \\
        Final learning-rate phase & Cosine decay & Cosine decay & Cosine decay \\
        Peak LR: transferred / new & $3\cdot10^{-5}$ / $3\cdot10^{-4}$ & Same & Same \\
        Final LR: transferred / new & $10^{-6}$ / $10^{-5}$ & Same & Same \\
        Selected weights & 340k EMA & 400k direct weights & Direct weights at endpoint \\
        \bottomrule
    \end{tabularx}
    \caption{Training schedules, counting repeated examples each time they are processed. All runs use nonpaged 8-bit AdamW with $(\beta_1,\beta_2)=(0.9,0.95)$ and $\epsilon=10^{-8}$, global gradient clipping at 1, and weight decay 0.05 on matrix parameters except bias, normalization, and embeddings. Parameters are stored in FP32; denoisers use BF16 autocast.}
    \label{tab:supp-training}
\end{table*}

The exponential moving average (EMA) uses an asymptotic horizon of 80,000 processed examples and an update stride of 64. For an accumulated increment $\Delta n$, its decay is
\begin{equation}
    \beta(n,\Delta n)=
    \left[\min\left(e^{-8/80{,}000},\frac{1+n/8}{10+n/8}\right)\right]^{\Delta n/8}.
\end{equation}
We chose the checkpoints by inspecting generations on the development set: structure EMA at 340k updates and the directly optimized material weights at 400k updates. We use this pair throughout the paper unless a comparison explicitly varies one stage.

\section{Evaluation protocol}
\label{sec:supp-evaluation}

\subsection{Evaluation sets and confidence intervals}
We use 24 schematics for model selection and 96 for evaluation, divided equally between generation in empty space, completion, and repair. Each schematic comes from a different group of related builds (Section~\ref{sec:supp-data}). We generate two outputs per input with different random seeds, using the same seeds for compared conditions. The evaluation and development sets are separate from the adaptation training lists and the curated example collection.

\begin{table*}[t]
    \centering\small
    \begin{tabularx}{\textwidth}{@{}lYY@{}}
        \toprule
        Study & Population & Repetition and comparison \\
        \midrule
        Constructed contexts & 12 constructed inputs, four supplied worlds each & Two matched generations per world; 96 attempts \\
        World-conditioning ablation & Constructed contexts and 64 completion/repair schematics & Four conditions, two generations per input; 896 outputs \\
        Missing-block counts & 16 development completion/repair inputs & Two generations; 16,620 blocks to reconstruct \\
        Coordinate deletions & 24 completion and 24 repair schematics & First generation seed; repeated with both seeds \\
        Training budgets & 96 evaluation schematics; 32 per task & Two generations per schematic and trained model \\
        Visual compute comparisons & 24 fixed evaluation cases; eight per task & First generation seed, two training seeds; 48 pairs per contrast \\
        \bottomrule
    \end{tabularx}
    \caption{Inputs used in each experiment. Completion and repair are constructed from reference builds; scratch generation starts in empty space.}
    \label{tab:populations}
\end{table*}

Both sets were drawn from earlier validation collections. One development schematic and two evaluation schematics appear in saved structure-model diagnostic generations. We also report results excluding the two evaluation examples, leaving 31 scratch, 32 completion, and 31 repair inputs.

The 95\% confidence intervals use bootstrap resampling of input schematics. Each resample draws schematics with replacement, includes their outputs under both compared conditions, and recomputes the mean difference. Checkpoint and coordinate-deletion comparisons use 2,000 resamples. Their main results use the first generation seed; the two-seed results average the two outputs for each schematic first. The training-budget study uses 1,000 resamples for each training seed separately.

\subsection{Geometry and block-state metrics}
Let $T=\{x\in E:Y(x)\ne\mathrm{air}\}$ be target occupancy and $\widehat T$ predicted occupancy inside the edit. Full-edit IoU is $|T\cap\widehat T|/|T\cup\widehat T|$, including occupied repair cells already supplied in the input. For the training-budget comparison, we average IoU over the two generations of each schematic, then over all completion and repair schematics.

We also measure how many missing blocks are reconstructed. Let $N$ contain the target-occupied cells that are empty in the input:
\begin{equation}
    N=\{x\in E:Y(x)\ne\mathrm{air},\ V_x=1,\ W(x)=\mathrm{air}\}.
    \label{eq:supp-new}
\end{equation}
Here $V_x$ marks a legal block-state target. We call $N$ the required-new set. Its occupancy recall is the fraction filled after generation, and its block-state accuracy is the fraction filled with the correct type and properties. Counts summed across outputs give more weight to schematics with more missing blocks; the mean accuracies give each schematic equal weight.

For the original checkpoint comparisons, new-geometry IoU excludes occupied cells already present in the input and uses only cells with valid targets. The coordinate-deletion experiment scores block states at coordinates shared by the two compared shapes, as defined in Section~\ref{sec:supp-support}.

The constructed context tests use 12 designs, each in four surrounding worlds and with two generations per world. The request and edit bounds are fixed within a design. We mark connection cells $J$ where target occupancy meets supplied blocks at the sides of the selection. The adjacent editable cells that should contain air form
\begin{equation}
    F=(\operatorname{dilate}_6(J)\setminus J)\cap E\cap\{Y=\mathrm{air}\}.
\end{equation}
The connection-cell requirement is $|J\cap\widehat T|/|J|\ge0.8$. The empty-space requirement is that at least 80\% of $F$ be predicted as air. A third check asks whether two specified existing blocks on opposite sides of the selection are connected by a path of face-adjacent occupied cells. It includes generated and protected blocks within the observed region, but excludes the ground below the construction. An attempt passes only if all three checks pass.

The training-budget study also reports a strict reference-span test. It chooses an axis-aligned span of occupied cells in the reference build and the neighboring editable air cells before generation. Every span cell must be filled and every marked air cell must stay empty. For scratch generation, this tests reproduction of one reference layout, so another valid layout can fail.

\subsection{Visual evaluation}
A visual comparison contains seven images: the shared input world, followed by matched exterior, close, and cutaway views of A and B. We derive cameras from the input and target bounds before viewing either candidate. The close view frames the edit with a two-cell margin. The cutaway hides the half-space beyond the edit's middle $z$ plane to expose the interior. Both candidates use the same cameras and lighting, at 768-pixel resolution with 32 render samples. Blue wireframes show the edit bounds.

We render block states without running game updates. Extra block-entity data, such as sign text, are unavailable. Judges are asked to assess visible construction and leave unobservable behavior, such as redstone operation, unscored. They are also told to allow for the cutaway and the absence of a display ground plane.

Table~\ref{tab:supp-rubric} reproduces the dimension definitions exactly. All dimensions share the same ordinal anchors: 0 means clear visible failure; 1 means major problems with weak satisfaction; 2 means partial satisfaction with clear problems; 3 means mostly satisfied with limited problems; and 4 means strong visible satisfaction within the shown evidence. Unobservable or inapplicable dimensions receive null. The judge must also give one directly observed fact for each image and a separate preference per dimension: A, B, tie, or unobservable. We use the explicit preferences for the main-paper comparisons; the supplement also reports differences in the 0-4 scores.

\begin{table*}[t]
    \centering\small
    \begin{tabularx}{\textwidth}{@{}p{0.15\textwidth}Y@{}}
        \toprule
        Dimension & Definition supplied to judges \\
        \midrule
        Request match & Visible match to the requested object, overall form, style and material. A recognizable object may match the request despite construction defects; a coherent wrong object may have good construction but poor request match. Source prose can describe a larger object than the visible crop: do not invent hidden geometry or extra requirements. \\
        Context fit & Useful visible fit, connection or continuation into the shared supplied-before world, including a relevant geometric or material pattern when the request/context imposes it. Copied surroundings alone are insufficient. If no meaningful visible context obligation exists, return null, not 4. Score 4 requires positive evidence of fit. \\
        Local structure & Visible construction coherence of walls, stairs, openings, supports, access and interior organization. Judge actual geometry and block-state effects. Color/style/material mismatch alone does not reduce this score; a wrong stair, fence or door state can matter when it visibly changes geometry, access or connection. Absence of a display ground plane, or a floating sculpture in empty space, is not automatically a defect; require grounding/support only where the requested object or visible context imposes it. Connectivity alone does not establish playability. \\
        \bottomrule
    \end{tabularx}
    \caption{Dimension definitions quoted verbatim from the judging rubric.}
    \label{tab:supp-rubric}
\end{table*}

We use \texttt{gpt-6.1-sol} with high reasoning effort and \texttt{gemini-3.8-flash-high}. Earlier comparisons also contain responses from \texttt{gemini-4-argon-high}, which we report separately. Judges see the prompt and images, without checkpoint identities or training budgets.

For $n_+$ preferences for the later or higher-budget condition, $n_-$ preferences for the other condition, and $n_0$ ties, we define preference balance as
\begin{equation}
    b=\frac{n_+-n_-}{n_++n_-+n_0}.
\end{equation}
Ties stay in the denominator and contribute zero to the numerator. Unobservable and inapplicable responses are excluded from this ratio and counted separately. Checkpoint-comparison intervals use 2,000 bootstrap resamples of schematics.

\subsection{Response coverage and repeat controls}
Table~\ref{tab:supp-coverage} gives the number of usable responses for each experiment and control. In the training-budget comparison, each judge evaluates 48 pairs for each budget increase: 24 inputs, eight per task, under two training seeds. All 192 responses are usable. Context fit applies to the completion and repair cases; Flash also marks two 12-to-36 comparisons unobservable. We leave failed responses in the other experiments unscored.

\begin{table*}[t]
    \centering\small
    \begin{tabular}{@{}lrrrrrr@{}}
        \toprule
        Group & Planned attempts & Valid Sol & Valid Flash & Valid Argon & Invalid & Unknown \\
        \midrule
        Historical adjacent checkpoints & 1,920 & 947 & 854 & 91 & 26 & 2 \\
        Context and support & 800 & 397 & 278 & 110 & 15 & 0 \\
        Exact repeats & 256 & 126 & 117 & 9 & 4 & 0 \\
        Order swaps & 256 & 126 & 118 & 9 & 3 & 0 \\
        Identical-image controls & 64 & 32 & 15 & 17 & 0 & 0 \\
        Focused compute comparison & 192 & 96 & 96 & 0 & 0 & 0 \\
        \bottomrule
    \end{tabular}
    \caption{Response coverage for experiments and controls. Each attempt requests one judgment of a pair of outputs. The earlier experiments requested an OpenAI and a Google response per pair; the Google model changed between Flash and Argon. A valid response can still mark individual dimensions unobservable.}
    \label{tab:supp-coverage}
\end{table*}

For repeat controls, we present the same comparison again in the same order. For order controls, we exchange A and B, then map the answer back to the original candidate identities. We compare answers only when the same model responded both times and the dimension was observable. Table~\ref{tab:supp-controls} distinguishes changes involving ties from outright reversals. On construction quality, swapping order reverses 10/41 decisive Sol preferences and 26/83 decisive Flash preferences. Including changes to or from a tie gives 34/126 and 40/115. Repeating the original order also produces changes, so the table reports both controls.

\begin{table*}[t]
    \centering\small
    \begin{tabular}{@{}llrrrr@{}}
        \toprule
        Judge & Dimension & Repeat change & Repeat reversal & Swap change & Swap reversal \\
        \midrule
        Sol & Request match & 18/126 & 5/84 & 38/126 & 22/81 \\
        Sol & Context fit & 15/84 & 1/49 & 28/85 & 17/51 \\
        Sol & Local structure & 18/126 & 0/46 & 34/126 & 10/41 \\
        Flash & Request match & 17/114 & 13/97 & 33/115 & 27/96 \\
        Flash & Context fit & 17/77 & 9/56 & 29/77 & 22/55 \\
        Flash & Local structure & 22/114 & 13/86 & 40/115 & 26/83 \\
        \bottomrule
    \end{tabular}
    \caption{Preference changes on repeated and reordered comparisons. Changes include transitions to or from ties. Reversals require opposite decisive preferences, with a denominator restricted to pairs decisive both times. All denominators require the same model and observable responses on both presentations.}
    \label{tab:supp-controls}
\end{table*}

When shown identical images, all 64 valid responses tie on request match and construction quality. The 42 applicable context responses also tie; the other 22 have no context requirement.

\section{World-conditioning ablation}
\label{sec:supp-conditioning}

\subsection{Conditioning inputs}
We turn world conditioning off in either stage or both, using the same trained model in all four conditions. A disabled stage receives the empty observation input used during training dropout. We evaluate the 12 constructed designs with four world variants each, plus 32 completion and 32 repair schematics. Two generations per input give 224 outputs in each condition and 896 in total.

Turning off structure conditioning removes observed occupancy and block embeddings, including old editable content, together with the observation flags. The edit mask remains. The context encoder still runs on these inputs, so its output can encode the selection's shape. Turning off material conditioning removes the protected and old editable block embeddings, their validity flags, and observed-neighbor flags. We also set the palette indicator to zero. The candidate-validity flags remain, and the confidence feature is zero as in ordinary sampling. We make the same changes in both branches of text guidance.

The other uses of world information stay active: repair keeps existing occupied cells as candidates, and protected embeddings are overwritten after each material step. We also retain the task conditions and masks, and copy the original states outside the edit into the final output. The ablation isolates the added block-information channels within this sampling procedure.

We use the sampling settings in Section~\ref{sec:supp-method}, with quality score 9, no caption-style condition, and the Minecraft domain. Structure noise is identical across conditions. For materials, we assign noise by voxel coordinate so that shared cells receive the same noise even when the generated shapes differ. This also applies to the protected-context overwrite at each step. Each structure sample is reused with material conditioning on and off. All 896 outputs contain legal states and preserve the protected world. Four outputs are empty under material-only conditioning and four with neither stage conditioned.

We average the eight outputs for each constructed design before averaging across the 12 designs. For completion and repair, we average the two generations per schematic, then the 32 schematics. The 95\% intervals use 10,000 paired bootstrap resamples of whole designs or schematics.

\subsection{Connections and empty space}
The structure-stage inputs account for most of the change in connection success (Table~\ref{tab:supp-conditioning-context}). Before material assignment, the conditioned structure model already passes all checks in 53/96 attempts, compared with none without conditioning. The full model keeps these 53 successes, a gain of 55.21 percentage points [36.46, 72.92] over disabling both stages. Material conditioning can remove excess blocks by predicting air; it produces three successes from the unconditioned geometry.

\begin{table}[t]
    \centering\small
    \begin{tabular}{@{}lrrrr@{}}
        \toprule
        Conditioning & All pass & Join & Air & Connected \\
        \midrule
        Both stages & 53/96 & 98.61 & 68.28 & 98.96 \\
        Structure only & 53/96 & 98.61 & 68.36 & 98.96 \\
        Materials only & 3/96 & 59.91 & 46.98 & 70.83 \\
        Neither & 0/96 & 66.19 & 34.44 & 78.12 \\
        \bottomrule
    \end{tabular}
    \caption{Final geometry on the constructed inputs. All pass counts outputs meeting both 80\% thresholds and the connection check. Join and Air report the mean percentage of correctly occupied connection cells and correctly empty neighboring cells, before thresholding. Connected reports the percentage connecting the two specified blocks. Each of the 12 designs has four worlds and two generations.}
    \label{tab:supp-conditioning-context}
\end{table}

The two causeway designs each succeed in 8/8 attempts with both stages conditioned. The doorway arcade succeeds in only 1/8, and the railed bridge in 0/8 under every condition. Most failures involve filling cells specified as empty, even when the generated structure connects the existing blocks.

\subsection{Completion and repair}
Tables~\ref{tab:supp-conditioning-natural} and~\ref{tab:supp-conditioning-contrasts} report reconstruction of the original schematics. New-cell recall and new-state accuracy measure the missing target blocks in $N$ (Equation~\ref{eq:supp-new}); an omitted block counts as incorrect in both. IoU covers the whole edit, including occupied repair cells already present in the input. Overfill is the fraction of target-air cells incorrectly filled with blocks.

\begin{table*}[t]
    \centering\small
    \begin{tabular}{@{}llrrrr@{}}
        \toprule
        Task & World conditioning & New-cell recall & Target-air overfill & Occupancy IoU & New-state accuracy \\
        \midrule
        Completion & Both stages & 73.86 & 6.23 & 57.03 & 43.43 \\
        Completion & Structure only & 73.84 & 6.52 & 56.92 & 28.46 \\
        Completion & Materials only & 44.58 & 21.05 & 21.88 & 17.93 \\
        Completion & Neither & 45.51 & 24.54 & 20.85 & 10.84 \\
        \midrule
        Repair & Both stages & 88.08 & 1.10 & 87.81 & 60.95 \\
        Repair & Structure only & 87.72 & 1.09 & 86.93 & 31.40 \\
        Repair & Materials only & 42.39 & 15.15 & 40.72 & 27.96 \\
        Repair & Neither & 44.64 & 29.88 & 31.73 & 13.15 \\
        \bottomrule
    \end{tabular}
    \caption{Completion and repair results, in percent. Each mean averages two generations per schematic, then the 32 schematics. Lower overfill is better; higher values are better for the other measurements. Repair IoU includes occupied blocks already supplied in the input, while the required-new measurements count only cells that must be added.}
    \label{tab:supp-conditioning-natural}
\end{table*}

\begin{table*}[t]
    \centering\small
    \begin{tabular}{@{}llrrrr@{}}
        \toprule
        & & \multicolumn{2}{c}{Occupancy IoU} & \multicolumn{2}{c}{New-state accuracy} \\
        Task & Both stages minus & Difference & 95\% interval & Difference & 95\% interval \\
        \midrule
        Completion & Structure only & +0.11 & [-0.01, +0.27] & +14.97 & [+10.72, +19.69] \\
        Completion & Materials only & +35.15 & [+27.40, +43.92] & +25.50 & [+17.52, +34.28] \\
        Completion & Neither & +36.17 & [+28.22, +44.73] & +32.58 & [+24.42, +41.45] \\
        \midrule
        Repair & Structure only & +0.88 & [+0.23, +1.85] & +29.55 & [+23.93, +35.16] \\
        Repair & Materials only & +47.09 & [+40.40, +53.99] & +32.99 & [+24.14, +41.79] \\
        Repair & Neither & +56.07 & [+50.48, +61.43] & +47.80 & [+40.22, +55.23] \\
        \bottomrule
    \end{tabular}
    \caption{Accuracy gains from conditioning both stages, in percentage points. Each comparison uses two generations for each of 32 schematics. Intervals resample schematics, keeping their two generations together. Differences are computed before rounding the means.}
    \label{tab:supp-conditioning-contrasts}
\end{table*}

To check whether material conditioning improves block choices independently of missing geometry, we compare only target-occupied cells that both outputs fill. Among the newly required blocks, conditioning both stages instead of structure alone improves state accuracy by 20.24 points [14.52, 26.76] for completion and 32.60 [26.68, 38.58] for repair. Each comparison uses 64 generation pairs from 32 schematics. Including blocks already present in the input gives the same completion result and a repair gain of 40.71 points [34.88, 46.29]. 

Excluding the repair schematic used in earlier diagnostics leaves 31 examples. The gain from conditioning both stages over neither changes from 47.80 to 47.63 points [39.71, 55.32] for new-state accuracy, and from 56.07 to 56.30 points [50.56, 61.82] for IoU.

\section{Materials on incomplete geometry}
\label{sec:supp-support}

\subsection{Coordinate deletion}
We run the same material model on a complete reference shape and on versions with missing cells, then compare its block choices where both versions still have a candidate. The four inputs are reference occupancy, geometry generated by the structure model, and reference occupancy with either random or concentrated deletions. In repair tasks, all four keep occupied cells already present in the input. Protected context is the same throughout.

The structure model omitted 3,328 of 16,620 missing target blocks in the development comparison, about 20\%. We use this fraction to set the deletion count, removing $\operatorname{round}((3{,}328/16{,}620)|N|)$ coordinates from each reference shape. Random deletion samples without replacement from $N$. Concentrated deletion, labeled ``compact'' in the figures, chooses a random center and removes the nearest eligible cells by Manhattan distance. Both patterns remove the same number of cells. Gaps in the reference shape can leave the concentrated deletion split across disconnected parts.

We assign Gaussian noise by Minecraft coordinate, using separate fields for initialization and for the protected-context overwrite at each step. A cell receives the same noise under both shapes, regardless of which other coordinates have been removed.

\begin{figure*}[t]
    \centering
    \iflatexml
        \includegraphics[width=\textwidth]{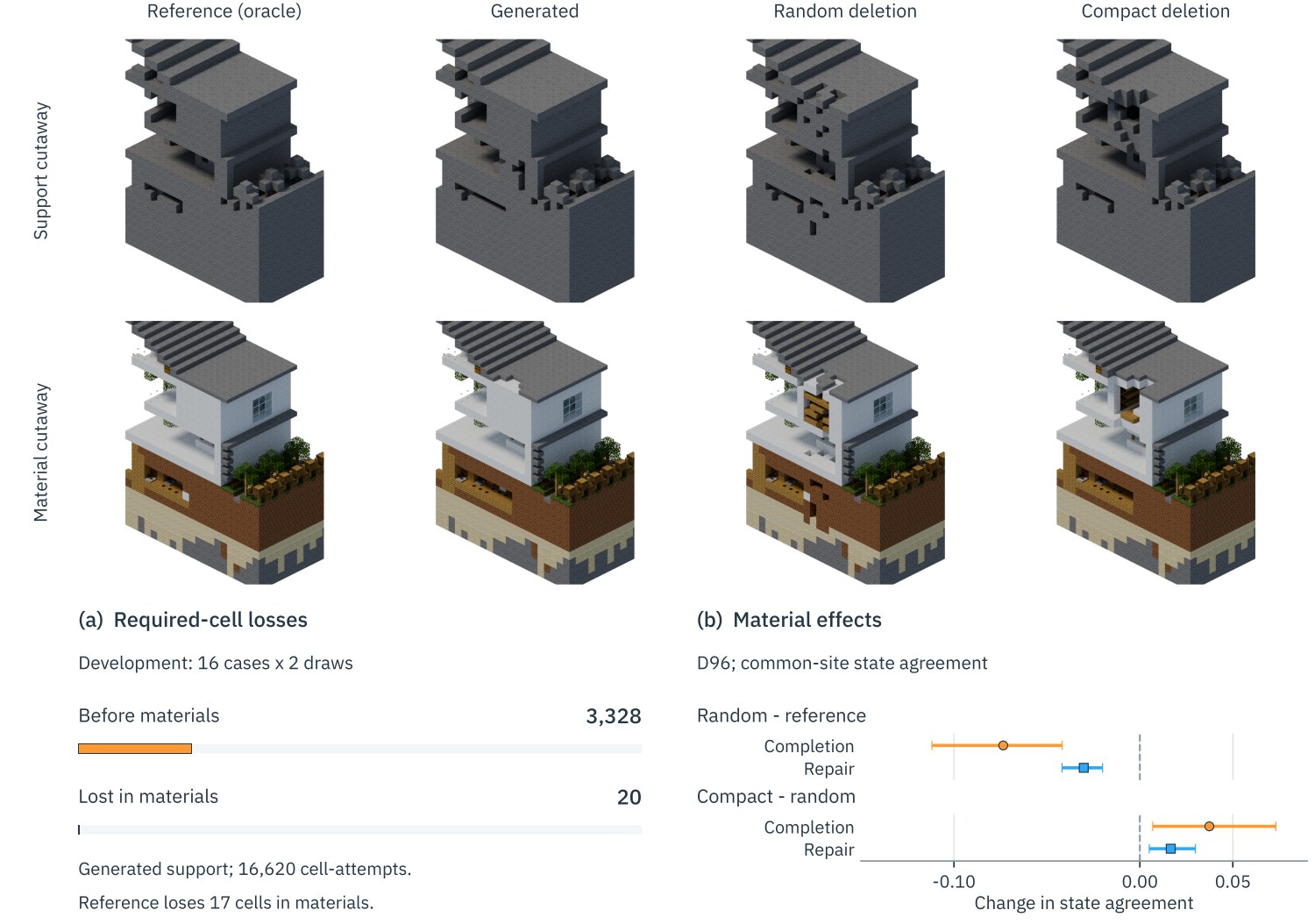}
    \else
        \includegraphics[width=\textwidth]{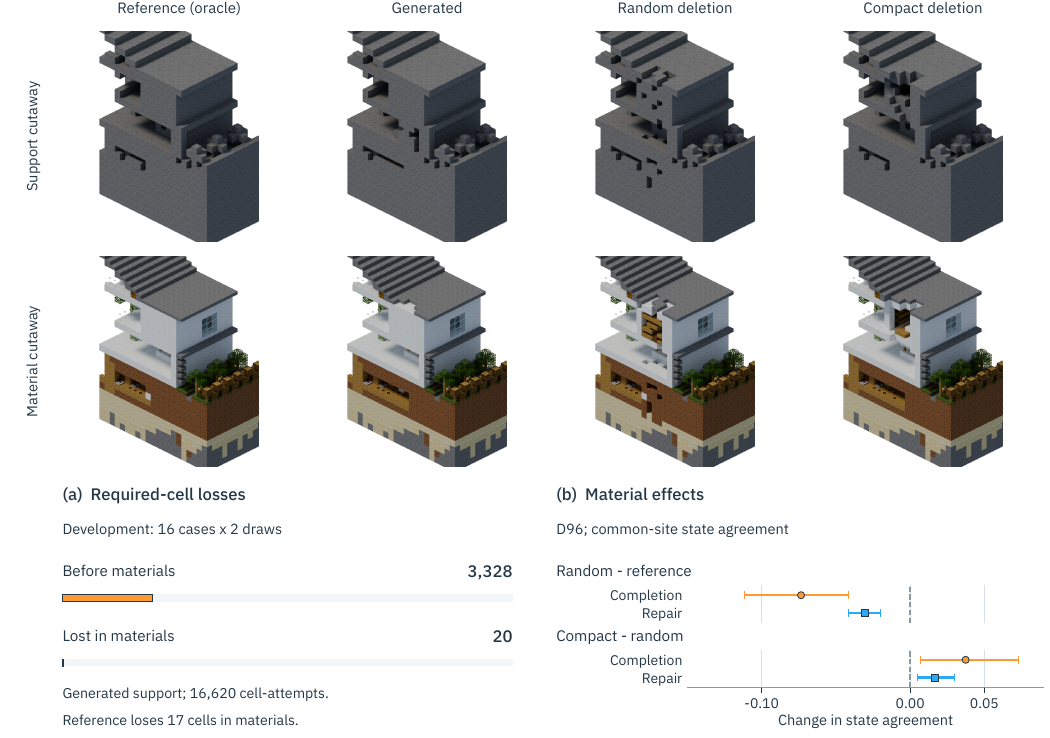}
    \fi
    \caption{Material prediction on complete and incomplete shapes. The completion example uses generated geometry, reference occupancy, and two deletion patterns, with the same material model and noise at shared coordinates. Panel (a) counts target blocks missing before and after material prediction on 16 development inputs with 2 generations each. Panel (b) measures exact-state agreement at cells shared by both conditions, using 24 completion and 24 repair evaluation inputs. Error bars are 95\% bootstrap intervals over schematics for the first generation seed.}
    \label{fig:support}
\end{figure*}

\subsection{Effects on geometry and materials}
The development comparison uses 16 completion and repair inputs with two generations each. Across these outputs, reconstructing the targets requires 16,620 new blocks. Table~\ref{tab:supp-deficit} counts locations missing before material generation and additional blocks removed by air predictions. With generated geometry, 3,328 blocks are already missing when material prediction begins, and the material model removes another 20 by predicting air.

\begin{table}[t]
    \centering\small
    \begin{tabular}{@{}lrrr@{}}
        \toprule
        Support & Missing before & Deleted & Missing after \\
        \midrule
        Reference (oracle) & 0 & 17 & 17 \\
        Generated & 3,328 & 20 & 3,348 \\
        Random deletion & 3,328 & 26 & 3,354 \\
        Compact deletion & 3,328 & 39 & 3,367 \\
        \bottomrule
    \end{tabular}
    \caption{Missing target blocks across 16 development inputs with two generations each. Across these 32 outputs, there are 16,620 blocks to reconstruct. ``Deleted'' counts candidates assigned air by the material model.}
    \label{tab:supp-deficit}
\end{table}

For evaluation, we choose 24 completion and 24 repair schematics. Within each task, we rank the 32 available inputs by
\begin{equation}
    I=\left(1-\frac{|T|}{|E|}\right)\frac{|N|}{|T|}.
\end{equation}
We take the 12 lowest and 12 highest values, breaking ties by sample hash. Low values favor densely occupied edits or few missing blocks; high values favor sparse edits with a larger fraction of blocks to reconstruct. Selection precedes generation.

For conditions $a$ and $b$ with candidate sets $S_a$ and $S_b$, let $C_{ab}=N\cap S_a\cap S_b$. We compare materials within a case using
\begin{equation}
    d_{ab}=\frac{1}{|C_{ab}|}\sum_{x\in C_{ab}}
    \left(\mathbf1[\widehat W_b(x)=Y(x)]-\mathbf1[\widehat W_a(x)=Y(x)]\right).
\end{equation}
This scores both outputs at the same target coordinates, omitting pairs with no shared cells. The shared set can differ between pairs of conditions.

\begin{figure*}[t]
    \centering
    \includegraphics[width=\textwidth]{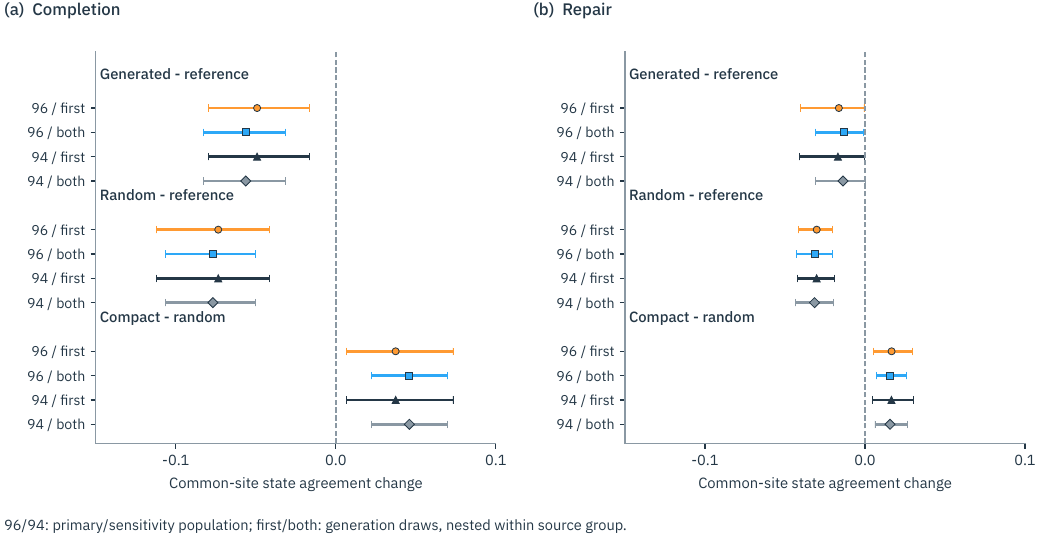}
    \caption{Changes in block-state accuracy after deleting coordinates. Each comparison scores only missing target blocks with a candidate coordinate in both shapes. The primary result uses the first generation seed on 24 completion and 24 repair schematics. Excluding previously used validation examples leaves 24 completion and 23 repair schematics. Two-seed results average the generations of each schematic. Error bars are 95\% bootstrap intervals over schematics.}
    \label{fig:supp-support-sensitivity}
\end{figure*}

With the first generation seed, random deletion lowers block-state accuracy relative to complete reference geometry by 7.35 percentage points for completion (95\% interval $[-11.18,-4.17]$) and 3.02 for repair ($[-4.19,-2.01]$). Concentrating the same number of deletions gives higher accuracy than scattering them: a difference of 3.74 points for completion ($[0.69,7.32]$) and 1.66 for repair ($[0.51,2.99]$). Averaging both generation seeds gives differences of 4.60 and 1.55 points. Figure~\ref{fig:supp-support-sensitivity} also shows the results after excluding the previously used repair schematic.

The material model was trained on complete target occupancy with occasional extra air candidates. Missing coordinates change both the shapes it sees and the neighborhoods used by its sparse convolutions and pooling.

\section{Training progress and compute budgets}
\label{sec:supp-compute}

\subsection{Original training runs}
We evaluate the original structure run at initialization and at 10k, 40k, 102k, 204k, and 340k updates, and the material run at initialization and at 40k, 80k, 160k, 280k, and 400k. Structure checkpoints use EMA weights after initialization. Material checkpoints use the directly optimized weights, labeled LIVE in the figures. For these comparisons, all weights are rounded through BF16 before loading into FP32 modules; latent normalization and positional frequencies remain in FP32. We also evaluate the final model at its original precision.

For the structure comparisons, we keep the 400k material model fixed. For the material comparisons, we keep the 340k structure model's candidate coordinates fixed. Figure~\ref{fig:supp-history} shows the change between each pair of adjacent checkpoints, measured by new-geometry IoU and block-state accuracy as defined in Section~\ref{sec:supp-evaluation}.

Most of the early geometry improvement occurs in the first 10k updates: new-geometry IoU rises by 0.3824 for completion and 0.4592 for repair on the first generation seed. Later progress depends on the task. Between 204k and 340k, completion changes by $-0.0055$ (95\% interval $[-0.0217,0.0101]$), while repair improves by 0.0183 ($[0.0095,0.0291]$). From 160k to 280k material updates, block-state accuracy changes by $-0.0231$ for completion ($[-0.0834,0.0282]$) and $+0.0817$ for repair ($[0.0489,0.1238]$).

\begin{figure*}[t]
    \centering
    \includegraphics[width=\textwidth]{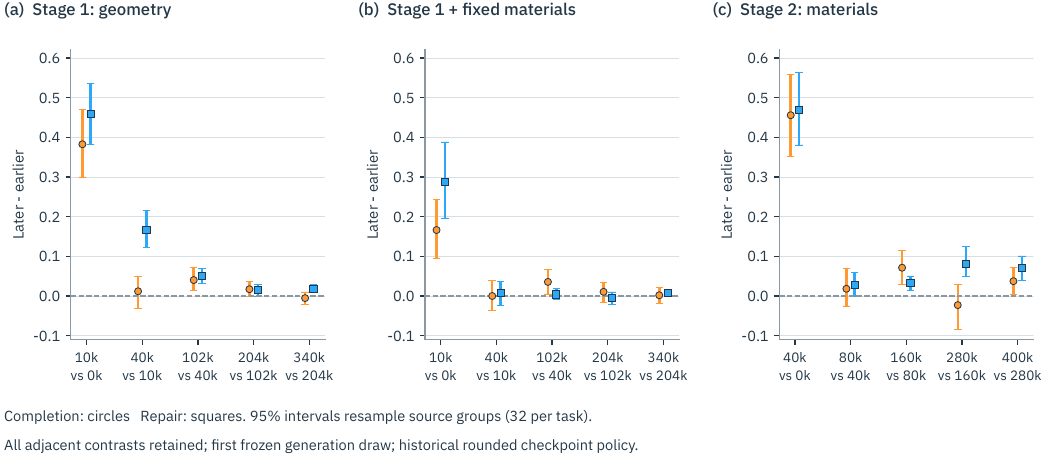}
    \caption{Changes between consecutive checkpoints from the original training runs. Panels show structure predictions, structure followed by the fixed material model, and materials on fixed candidate coordinates. Completion and repair each supply 32 schematics for the first-seed comparison. Intervals use 2,000 paired resamples of schematics. All checkpoints use the same BF16 rounding.}
    \label{fig:supp-history}
\end{figure*}

On completion, Sol prefers 10k over initialization for request match in 25 cases, favors initialization in five, and ties two. For local structure, the same transition gets 14 later preferences, two earlier, and 16 ties. The 280k-to-400k material comparison on completion has five later preferences, two earlier, and 25 ties for local structure.

\subsection{Independent training budgets}
We also train the structure model independently for budgets of 12, 36, and 84 L4 GPU-hours. Every run starts from the pretrained TRELLIS flow and new world-conditioning parameters. We keep the architecture, training data, objective, and optimizer settings fixed. The learning rate warms up for the first 5\% of each run, stays at its peak until 20\%, then follows a cosine decay to the endpoint. We fit the learning-rate schedule to each duration following Chinchilla~\cite{hoffmannEmpiricalAnalysisComputeoptimal2022}.

We repeat all three budgets with two training seeds and train a third seed at 84 GPU-hours. Tables~\ref{tab:supp-compute-native} and~\ref{tab:supp-compute-paired} give the endpoint measurements and paired changes in IoU, including results after excluding the earlier validation examples.

\begin{table*}[t]
    \centering\small
    \begin{tabular}{@{}llrrrrr@{}}
        \toprule
        Seed & Budget & IoU, all inputs & IoU, exclusions & Required-new recall & Strict pass & Scratch strict pass \\
        \midrule
        0 & Initialization & 0.232428 & 0.227966 & 23,579/67,124 & 2/192 & 0/64 \\
        0 & 12 GPUh & 0.449459 & 0.444519 & 44,681/67,124 & 8/192 & 0/64 \\
        0 & 36 GPUh & 0.564844 & 0.559956 & 45,820/67,124 & 21/192 & 1/64 \\
        0 & 84 GPUh & 0.641285 & 0.637481 & 53,348/67,124 & 24/192 & 0/64 \\
        \midrule
        1 & Initialization & 0.232428 & 0.227966 & 23,579/67,124 & 2/192 & 0/64 \\
        1 & 12 GPUh & 0.454546 & 0.450522 & 44,310/67,124 & 12/192 & 0/64 \\
        1 & 36 GPUh & 0.571874 & 0.567223 & 51,005/67,124 & 18/192 & 0/64 \\
        1 & 84 GPUh & 0.649919 & 0.646243 & 52,285/67,124 & 23/192 & 0/64 \\
        \midrule
        2 & Initialization & 0.232428 & 0.227966 & 23,579/67,124 & 2/192 & 0/64 \\
        2 & 84 GPUh & 0.642624 & 0.638627 & 51,484/67,124 & 25/192 & 0/64 \\
        \bottomrule
    \end{tabular}
    \caption{Structure results at each training budget. IoU averages completion and repair: 64 schematics with two generations each, reduced to 63 schematics after excluding earlier validation use. Recall counts reconstructed blocks across outputs. The strict test requires every reference-span cell and its marked neighboring air cells to be correct. These counts use all evaluation inputs. Every model produces nonempty scratch outputs in 64/64 attempts.}
    \label{tab:supp-compute-native}
\end{table*}

\begin{table*}[t]
    \centering\small
    \begin{tabular}{@{}llrrrr@{}}
        \toprule
        Contrast & Seed & IoU change & 95\% interval & After exclusions & 95\% interval \\
        \midrule
        36 minus 12 & 0 & +0.115384 & [0.078805, 0.154768] & +0.115437 & [0.075785, 0.156465] \\
        36 minus 12 & 1 & +0.117328 & [0.084362, 0.153182] & +0.116701 & [0.083196, 0.152891] \\
        84 minus 36 & 0 & +0.076441 & [0.051514, 0.098808] & +0.077525 & [0.051190, 0.101263] \\
        84 minus 36 & 1 & +0.078045 & [0.055530, 0.101629] & +0.079020 & [0.056820, 0.102193] \\
        84 minus init & 2 & +0.410196 & [0.357663, 0.460411] & +0.410661 & [0.359126, 0.461359] \\
        \bottomrule
    \end{tabular}
    \caption{Changes in full-edit IoU between training budgets. Intervals resample schematics and retain both generations. The exclusion analysis removes the inputs with known earlier validation use.}
    \label{tab:supp-compute-paired}
\end{table*}

For reference, the original 340k structure checkpoint has full-edit IoU 0.5683 for completion and 0.8758 for repair, averaging to 0.7220 over the 64 schematics. These measurements use the original-precision weights and two generations per schematic. The world-conditioning experiment evaluates the final output of this structure checkpoint and the 400k material checkpoint: its completion and repair IoUs are 0.5703 and 0.8781, averaging to 0.7242.

IoU rewards removing excess blocks as well as restoring missing ones. This distinction matters on the development set: the two 36-hour models reconstruct 8,075 and 8,286 of 16,620 missing blocks, fewer than the 9,279 reconstructed at initialization, yet their IoUs improve from 0.1714 to 0.5116 and 0.4845. On the evaluation set, both measurements improve: the reconstructed-block counts rise from 23,579/67,124 at initialization to 45,820/67,124 and 51,005/67,124 at 36 hours.

At 84 GPU-hours, all three models produce nonempty scratch outputs in 64/64 generations, but none passes the strict reference-span test for scratch generation. Across all tasks, they pass in 24/192, 23/192, and 25/192 attempts.

\subsection{Visual comparisons across budgets}
We apply the fixed 400k material model to the same 24 inputs for each of the two training seeds. Table~\ref{tab:supp-compute-judges} gives all preferences between adjacent budgets. Figure~\ref{fig:supp-compute-judges} separates the seeds and shows changes in ordinal scores, with bootstrap intervals over schematics.

\begin{table*}[t]
    \centering\small
    \begin{tabular}{@{}lllrrrrr@{}}
        \toprule
        Judge & Contrast & Dimension & Higher & Tie & Lower & Unobservable & Inapplicable \\
        \midrule
        Sol & 36 vs. 12 & Request match & 24 & 10 & 14 & 0 & 0 \\
        Sol & 36 vs. 12 & Context fit & 20 & 6 & 6 & 0 & 16 \\
        Sol & 36 vs. 12 & Local structure & 14 & 25 & 9 & 0 & 0 \\
        Sol & 84 vs. 36 & Request match & 14 & 20 & 14 & 0 & 0 \\
        Sol & 84 vs. 36 & Context fit & 13 & 10 & 9 & 0 & 16 \\
        Sol & 84 vs. 36 & Local structure & 13 & 28 & 7 & 0 & 0 \\
        \midrule
        Flash & 36 vs. 12 & Request match & 31 & 3 & 14 & 0 & 0 \\
        Flash & 36 vs. 12 & Context fit & 21 & 2 & 7 & 2 & 16 \\
        Flash & 36 vs. 12 & Local structure & 32 & 3 & 13 & 0 & 0 \\
        Flash & 84 vs. 36 & Request match & 26 & 9 & 13 & 0 & 0 \\
        Flash & 84 vs. 36 & Context fit & 16 & 6 & 10 & 0 & 16 \\
        Flash & 84 vs. 36 & Local structure & 26 & 7 & 15 & 0 & 0 \\
        \bottomrule
    \end{tabular}
    \caption{Visual preferences across two training seeds and 24 inputs per seed. Higher and lower refer to the training budget. Each row contains 48 responses; context fit is inapplicable to scratch generation.}
    \label{tab:supp-compute-judges}
\end{table*}

\begin{figure*}[!p]
    \centering
    \includegraphics[width=\textwidth]{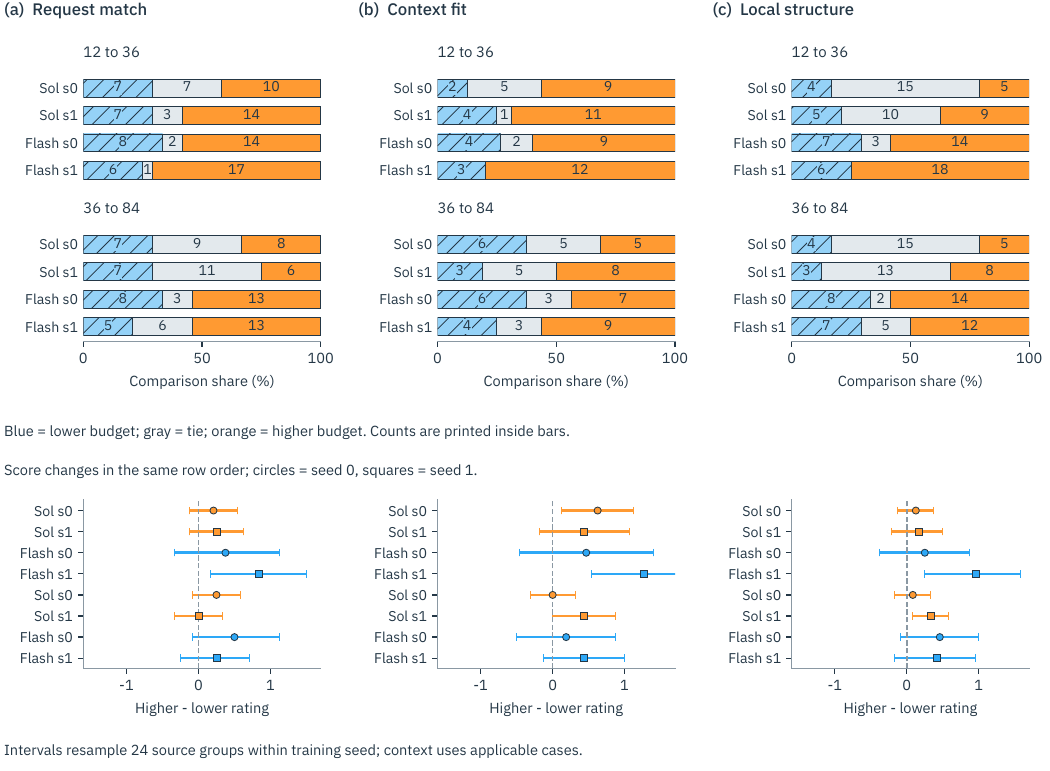}
    \caption{Visual judgments for each training seed. Blue denotes lower-budget preferences, gray ties, and orange higher-budget preferences. Score-change intervals resample schematics. Each panel reports one judge and training seed.}
    \label{fig:supp-compute-judges}
\end{figure*}

Both judges favor the first budget increase more consistently. For 84 versus 36 hours, Sol is evenly split on request match and gives many ties for construction quality; Flash more often favors 84.

\section{Resources and reproducibility}
\label{sec:supp-resources}

The main model uses 6 L4 GPUs for each training stage, with a global batch of six. The 340k structure updates process 2.04M examples and the 400k material updates process 2.40M, counting repeated schematics and crops.

The independent training-budget study used 298.63 L4 GPU-hours in total. Table~\ref{tab:supp-costs} gives the time used by each run. The 12-, 36-, and 84-hour labels are budget allowances; training schedules were set in advance to finish within them.

\begin{table}[!ht]
    \centering\small
    \begin{tabular}{@{}rrr r@{}}
        \toprule
        Allowance & Seed & Examples processed & L4 GPU-hours \\
        \midrule
        12 & 0 & 18,240 & 10.2675 \\
        12 & 1 & 18,240 & 10.0667 \\
        36 & 0 & 56,040 & 30.4700 \\
        36 & 1 & 56,040 & 30.4467 \\
        84 & 0 & 130,440 & 70.8967 \\
        84 & 1 & 130,440 & 71.2067 \\
        84 & 2 & 130,440 & 70.7833 \\
        \bottomrule
    \end{tabular}
    \caption{GPU time for the independent structure-training runs. Allowances are in L4 GPU-hours. The third 84-hour run includes a failed first attempt; setup checks and overhead bring the total to 298.63 GPU-hours.}
    \label{tab:supp-costs}
\end{table}

The published \trellis{} 1.0 XL recipe uses 64 A100-40GB GPUs for 400k updates at batch 256, processing 102.4M examples~\cite{xiangStructured3DLatents2025}. Our structure and material runs process $2.04/102.4=1.99\%$ and $2.40/102.4=2.34\%$ as many examples, approximately 50 and 43 times fewer.

We initialize from \path{microsoft/TRELLIS-text-xlarge}. The selected Dirtflow checkpoints and sampling settings are described in Sections~\ref{sec:supp-data} and~\ref{sec:supp-method}. We do not redistribute the externally sourced training corpus.

\section{Design alternatives and future work}
\label{sec:supp-alternatives}

We chose to predict block grids because the training schematics already provide the states that must be placed in the world. Generating a mesh first would require converting its geometry and appearance back into blocks, including properties such as stair orientation. The categorical readout learns these choices directly from Minecraft examples while reusing TRELLIS's text-conditioned flows.

Program generation offers a different advantage: code can specify exact dimensions and repeated patterns. Luban~\cite{guoLubanBuildingOpenEnded2024} uses CAD programs and execution feedback for construction. Direct block generation is useful when the desired result is easier to describe through examples than to encode as a program. A larger construction could use both, with code laying out streets or repeated structures and the model generating individual buildings within them.

The separation of structure and materials is a constraint we would change in a next model. If the structure stage omits part of a roof, the material stage has no cells at which to rebuild it. Joint prediction of occupancy and block states would allow a material choice to change the geometry too. Categorical diffusion is one option; Dream-Cubed~\cite{merinoDreamCubedControllableGenerative2026} studies categorical and continuous-embedding diffusion for Minecraft. Within the current architecture, training materials on generated or incomplete shapes would better match the inputs used at inference.

Rescaling large schematics is a particular concern for the training data. It changes the widths of walls and openings while block types such as stairs retain their fixed in-game geometry. We would prioritize preserving the original block scale through larger training regions and better selection of smaller builds. Captions should describe the region actually used for training, and data from full maps could provide more varied surroundings than isolated schematics.

We would also reconsider the text encoder. Keeping CLIP ViT-L/14 let us reuse TRELLIS's text cross-attention, but its tokenizer truncates prompts to 77 tokens, including special tokens. Longer requests can lose part of the instruction before the generator sees it. A text encoder designed for longer, detailed descriptions is a priority for improving instruction following.

Beyond one selection, successive edits could construct an entire scene. For a request such as ``build a city'', a system could choose a street layout, select regions for buildings, and generate each within the world built so far.

\newpage
\section{Examples and failure cases}
\label{sec:supp-examples}

The cover and Figure~\ref{fig:supp-gallery} contain 66 generations selected after viewing the outputs. They include houses and trees generated in empty space and within existing terrain. Each image carries its exact prompt, with smaller input views where surroundings were provided. All use the serving settings in Section~\ref{sec:supp-method}: 30 Euler steps per stage, text guidance 5, batched guidance, and placement rules.

Houses and trees mostly have coherent shapes and recognizable construction patterns. Closer inspection can reveal patchy materials or missing requested parts. With longer prompts, the model may produce the main object while omitting a requested addition or relationship.

\begin{figure*}[!t]
    \centering
    \iflatexml
        \includegraphics[width=0.96\textwidth]{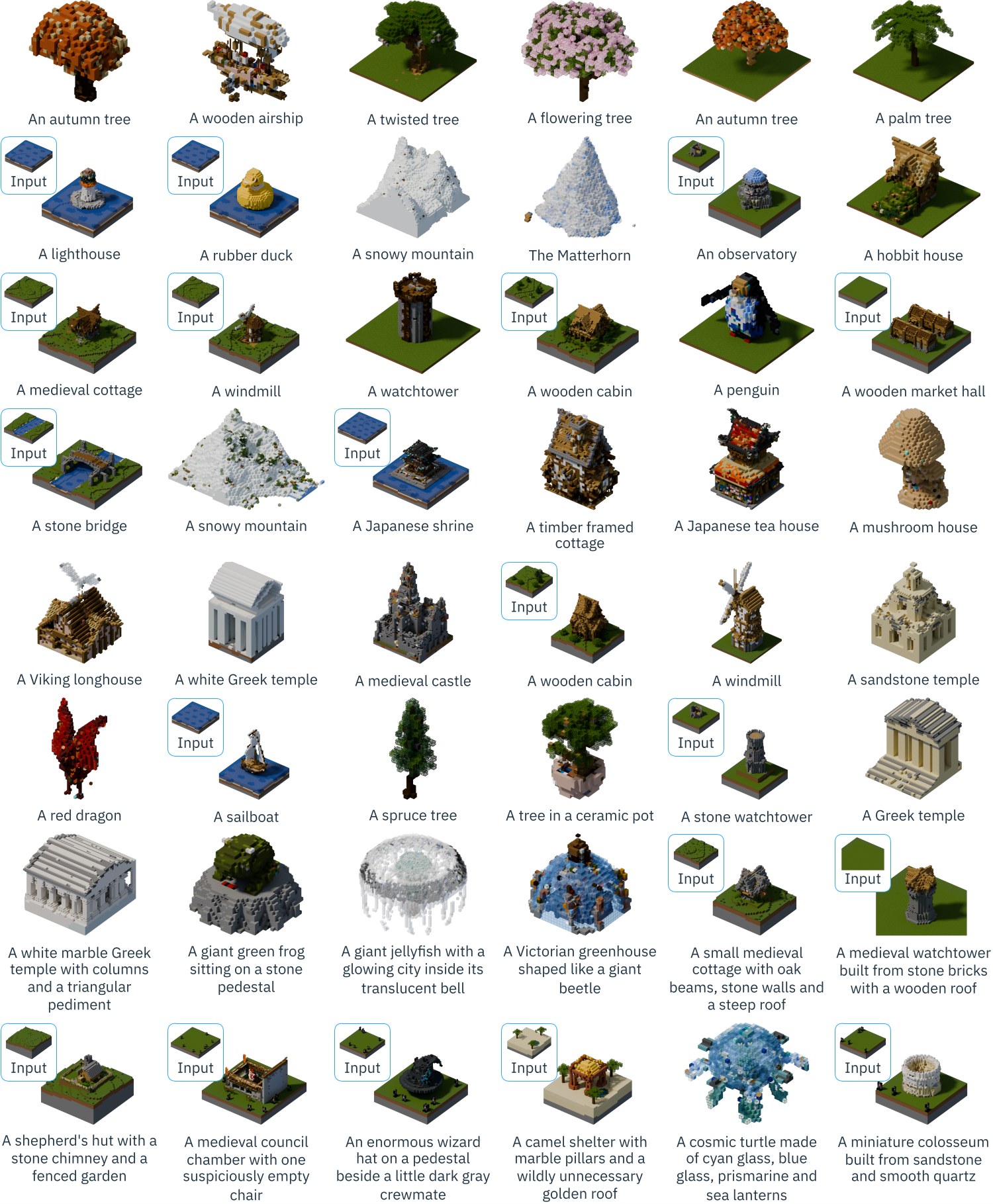}
    \else
        \includegraphics[width=0.96\textwidth]{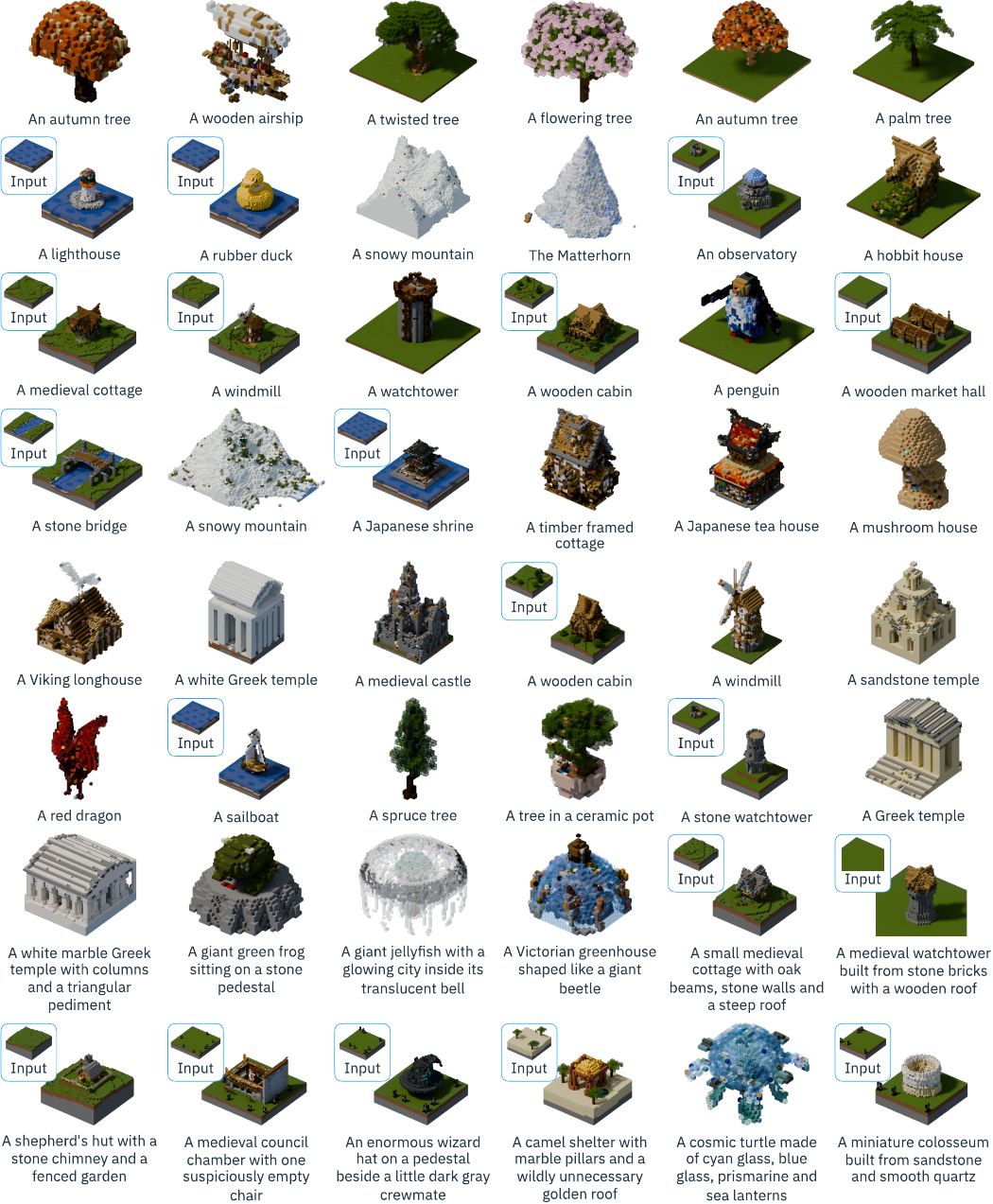}
    \fi
    \caption{The other 48 selected generations, excluding the 18 on the cover. Labels give exact prompts; 19 examples have smaller views of the input. All use 30 steps per stage, CFG 5, batched guidance, and the serving placement rules. Examples were selected after viewing the outputs.}
    \label{fig:supp-gallery}
\end{figure*}

Figure~\ref{fig:supp-fixed-examples} uses the first evaluation identifier in each task, training seed 0, and the first generation seed. We chose these identifiers before inspecting output quality. The unchanged surroundings remain visible in these images.

The directional-state test fixes a 360-cell roof and asks the material model for north-facing oak stairs, then south-facing stairs. Both outputs contain 120 oak stairs, but none has the requested orientation.

Figure~\ref{fig:supp-stage-endpoints} shows four examples before and after material assignment. The neutral structure view comes directly from the occupancy decoder, before candidate selection. The textured view shows the final serving output, including placement rules.

\begin{figure*}[!p]
    \centering
    \iflatexml
        \includegraphics[width=0.92\textwidth]{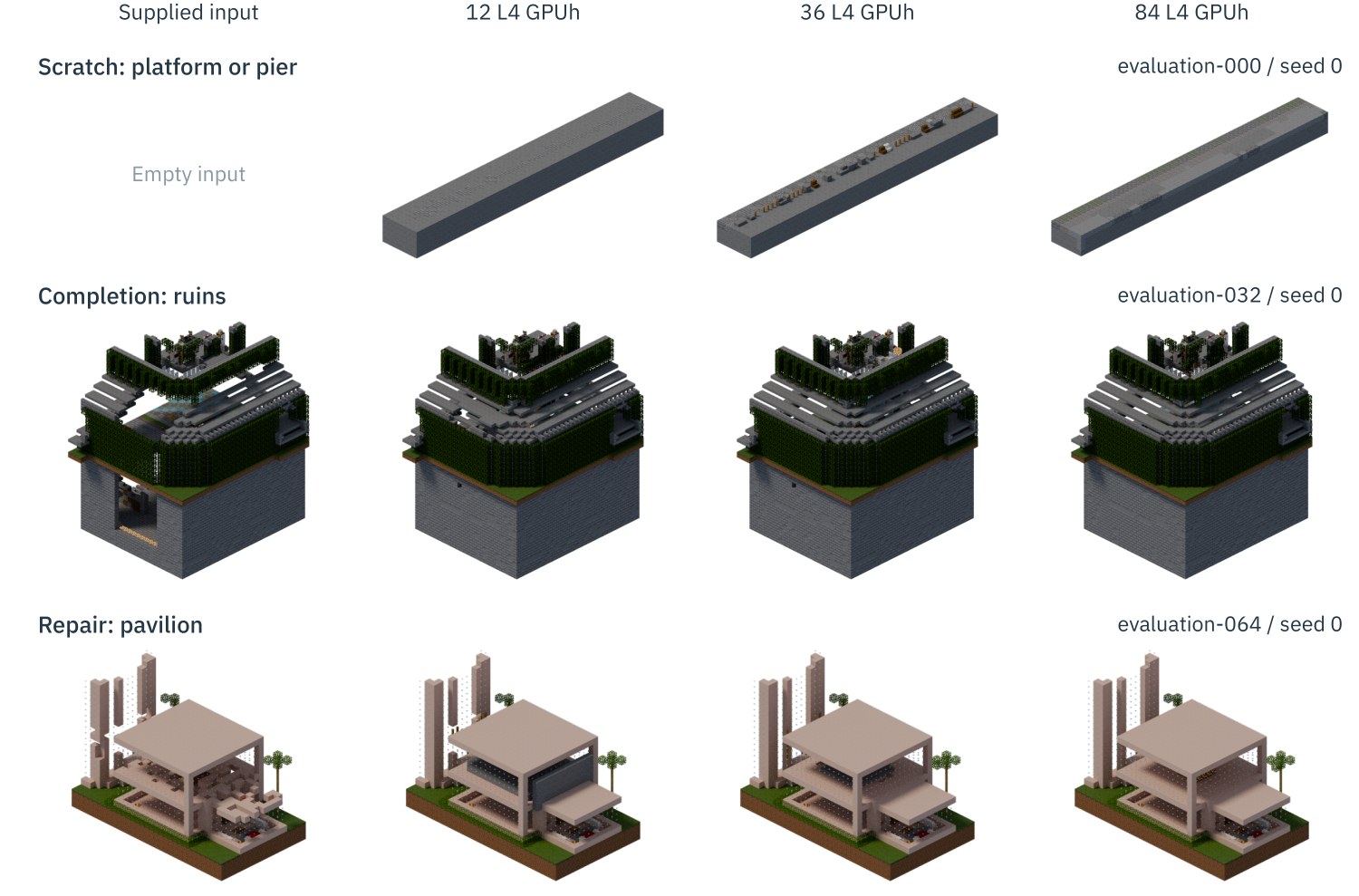}
    \else
        \includegraphics[width=0.92\textwidth]{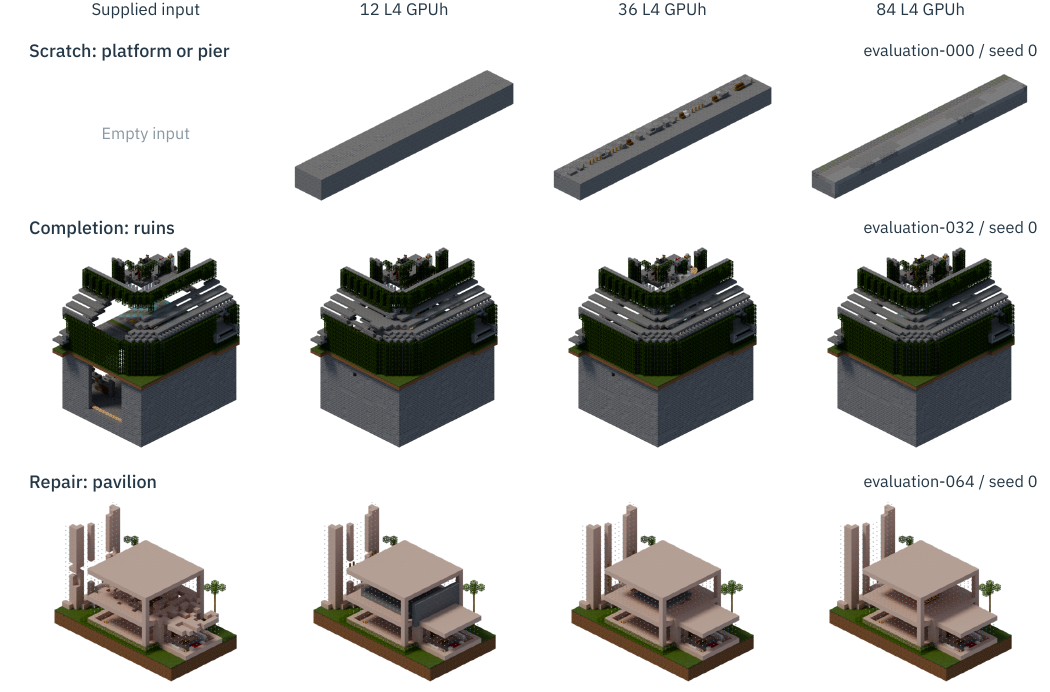}
    \fi
    \caption{The first evaluation input from each task, shown across training budgets. We use training seed 0, the first generation seed, the fixed material model, and no placement rules. Input worlds and cameras are the same within each row.}
    \label{fig:supp-fixed-examples}
\end{figure*}

\begin{figure*}[!p]
    \iflatexml\else\vspace{-9pt}\fi
    \centering
    \iflatexml
        \includegraphics[width=0.92\textwidth]{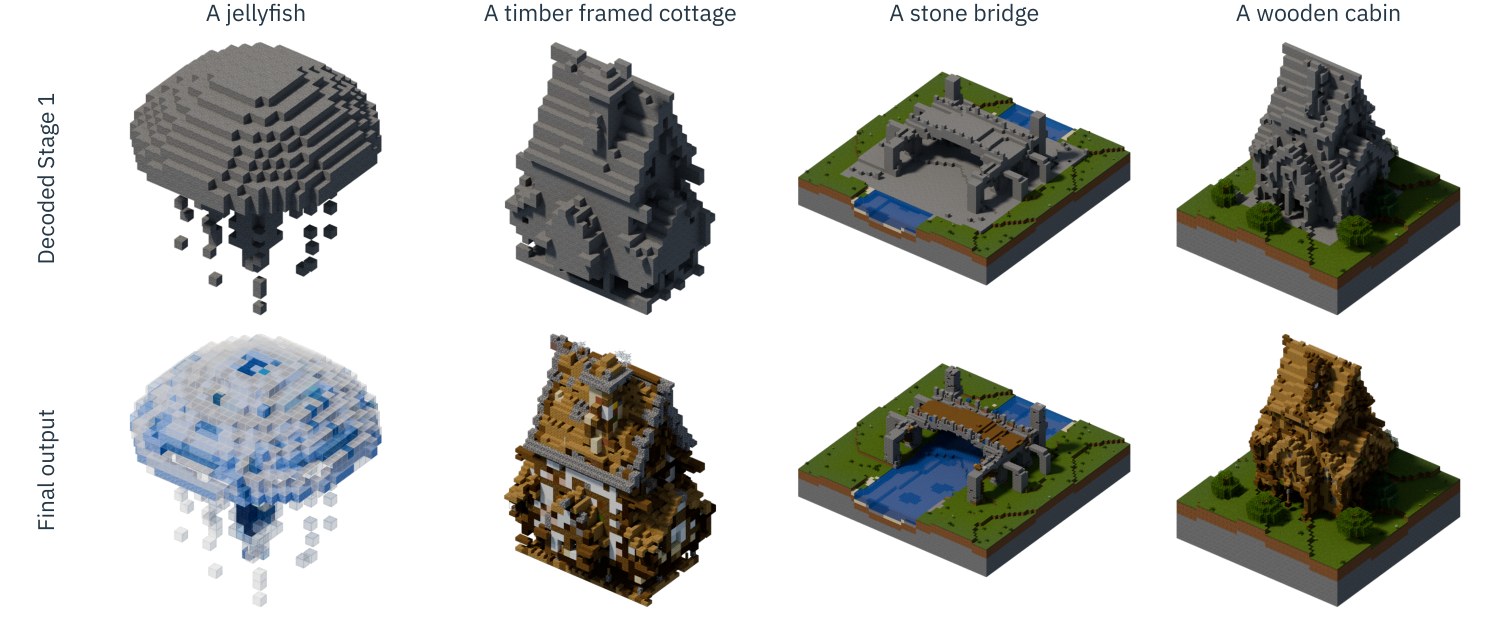}
    \else
        \includegraphics[width=0.92\textwidth]{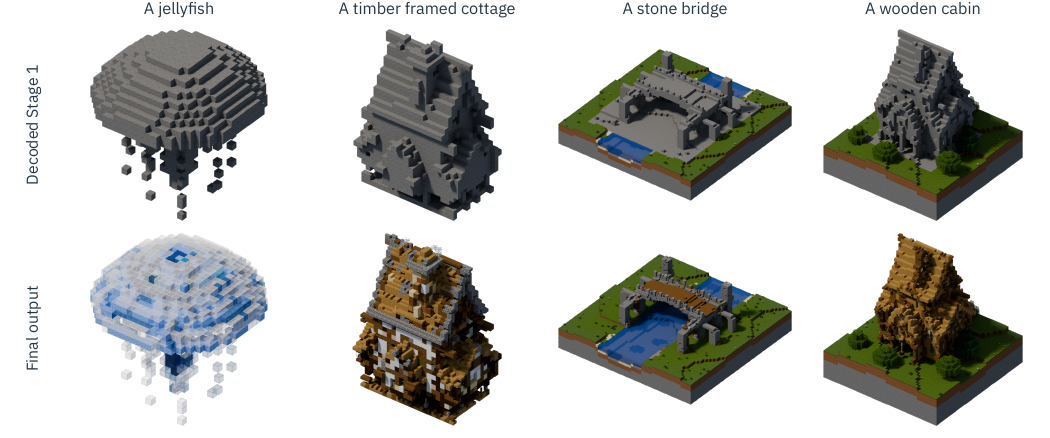}
    \fi
    \caption{Decoded occupancy and final block states for four demonstrations. The neutral view shows the VAE decoder's output before candidate selection; the textured view includes material prediction and serving placement rules. The bridge and cabin include the supplied surroundings.}
    \label{fig:supp-stage-endpoints}
\end{figure*}

\FloatBarrier

\fi
\end{document}